\documentclass[10pt,twocolumn,letterpaper]{article}

\usepackage{kvpreprint}
\usepackage{multirow}
\usepackage{chapterbib}

\definecolor{linkblue}{rgb}{0.21,0.49,0.74}
\usepackage[pagebackref,breaklinks,colorlinks,allcolors=linkblue,pdfusetitle]{hyperref}
\title{KV-SLAM: Real-Time SLAM via Flexible KV Caching}
\author{%
    Shuyuan Zhang\textsuperscript{*},\enspace
    Yuzhou Cheng\textsuperscript{*},\enspace
    Marwan Taher,\enspace
    Andrew J. Davison\\[3pt]
    Department of Computing, Imperial College London\\[3pt]
    {\small\url{https://booksource1.github.io/kv-slam/}}
}
\hypersetup{pdfauthor={Shuyuan Zhang, Yuzhou Cheng, Marwan Taher, Andrew J. Davison}}

\begin{document}
\twocolumn[{
    \renewcommand\twocolumn[1][]{#1}
    \maketitle
    \centering
    \vspace{-0.6cm}
    \includegraphics[width=0.95\linewidth]{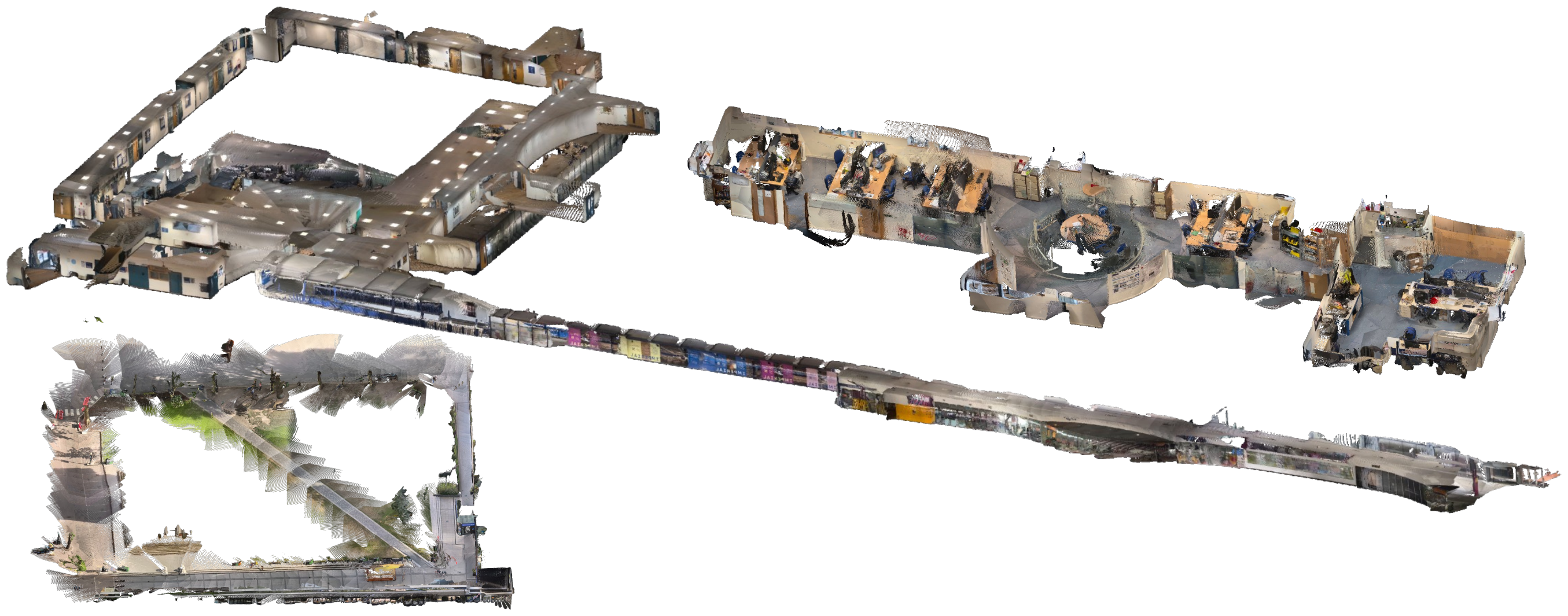}
    \captionof{figure}{\textbf{3D mapping across diverse environments.} From handheld smartphone videos, KV-SLAM reconstructs a multi-level building with long corridors (top left; 16,200 frames; 25.6 FPS), a multi-room indoor scene (top right; 8,086 frames; 30.4 FPS), and an outdoor square (bottom left; 11,357 frames; 28.5 FPS). The system runs in real time on a single consumer GPU using off-the-shelf $\pi^3$X for both tracking and mapping.}
    \label{fig:teaser}
    \vspace{0.1cm}
}]
\begingroup
    \renewcommand{\thefootnote}{\fnsymbol{footnote}}
    \footnotetext[1]{These authors contributed equally to this work.}
\endgroup
\begin{abstract}

We present KV-SLAM, a real-time monocular dense SLAM system built around flexible key–value (KV) caching with an off-the-shelf geometry model. A bounded local cache supports frame-level tracking, while a persistent global keyframe map retains a longer history. When the cache lacks sufficient geometric support, KV-SLAM selects views from the global map. It rebuilds the cache from these views if they suffice. Otherwise, it adds the current frame as a keyframe and builds the cache from both. This design enables continued localisation in mapped regions while controlling keyframe growth. KV-SLAM achieves state-of-the-art performance across indoor and outdoor benchmarks and runs at approximately 35 FPS end-to-end on 7-Scenes using a single consumer GPU.

\end{abstract}

\section{Introduction}
\label{sec:intro}

Visual simultaneous localisation and mapping (SLAM) estimates camera motion while building a map that can be used again~\cite{klein2007ptam,mur2015,campos2021orbslam3}. It provides a geometric foundation for spatial AI applications, including robotics, autonomous vehicles, and VR/AR.

Recent multi-view geometry foundation models infer camera poses and dense 3D structure directly from images~\cite{wang2025vggt,wang2025pi3,lin2025da3}. These models offer strong geometric priors without task-specific training for each scene. However, their global attention  becomes increasingly expensive as the input set grows.
In a streaming setting, jointly processing an ever-growing image history requires repeated inference on earlier views, increasing computation and memory use and making these models difficult to apply to real-time SLAM.

To reduce repeated computation in streaming inference, recent approaches train models with causal attention~\cite{chen2026geometric,zhuo2025streamvggt} or recurrent state~\cite{wang2025cut3r} to process frames incrementally. However, their predictions may drift over long sequences, and caching keys and values for all past frames can increase memory use and per-frame computation.
KV-Tracker~\cite{taher2025kv} provides training-free, real-time pose tracking using a key--value (KV) cache whose memory and attention costs grow with the number of keyframes. 
Another approach applies off-the-shelf geometry models to overlapping temporal windows, aligns the resulting reconstructions using shared views, and optimises them globally~\cite{maggio2025vggt,maggio2025vggt-slam2,deng2025vggtlong}. However, pose estimates are available only after each window has been collected and processed.

In this work, we present KV-SLAM, a real-time monocular dense SLAM system built around flexible key-value (KV) caching for operation across diverse, large-scale environments, as shown in Fig.~\ref{fig:teaser}.
Using an off-the-shelf geometry model, KV-SLAM maintains a compact local cache of active keyframes for frame-level tracking. When the cache provides insufficient geometric support, the system renews it using views from the global map or extends the map with a new keyframe. New keyframes connect to their support views in a global \(\mathrm{Sim}(3)\) graph, linking local reconstruction to global optimisation.

We demonstrate that KV-SLAM supports continued localisation in previously mapped regions while controlling keyframe growth.
We also achieve state-of-the-art performance across indoor and outdoor benchmarks while running at approximately 35 FPS end-to-end on 7-Scenes using a single consumer GPU.

In summary, our contributions are:
\begin{itemize}[leftmargin=*,nosep]
    \item  A real-time monocular dense SLAM system with flexible KV caching that draws on a persistent global map, enabling frame-level tracking and on-demand mapping with a single off-the-shelf geometry model.
    \item A geometric support view selection strategy that manages the local cache through map reuse or local mapping, jointly defining local reconstruction contexts and their connections in the global \(\mathrm{Sim}(3)\) graph.
    \item State-of-the-art performance across indoor and outdoor benchmarks while running at approximately 35 FPS end-to-end on 7-Scenes using a single consumer GPU.
\end{itemize}

\section{Related Work}
\label{sec:related}
\begin{figure*}[t]
    \centering
    \includegraphics[width=\linewidth]{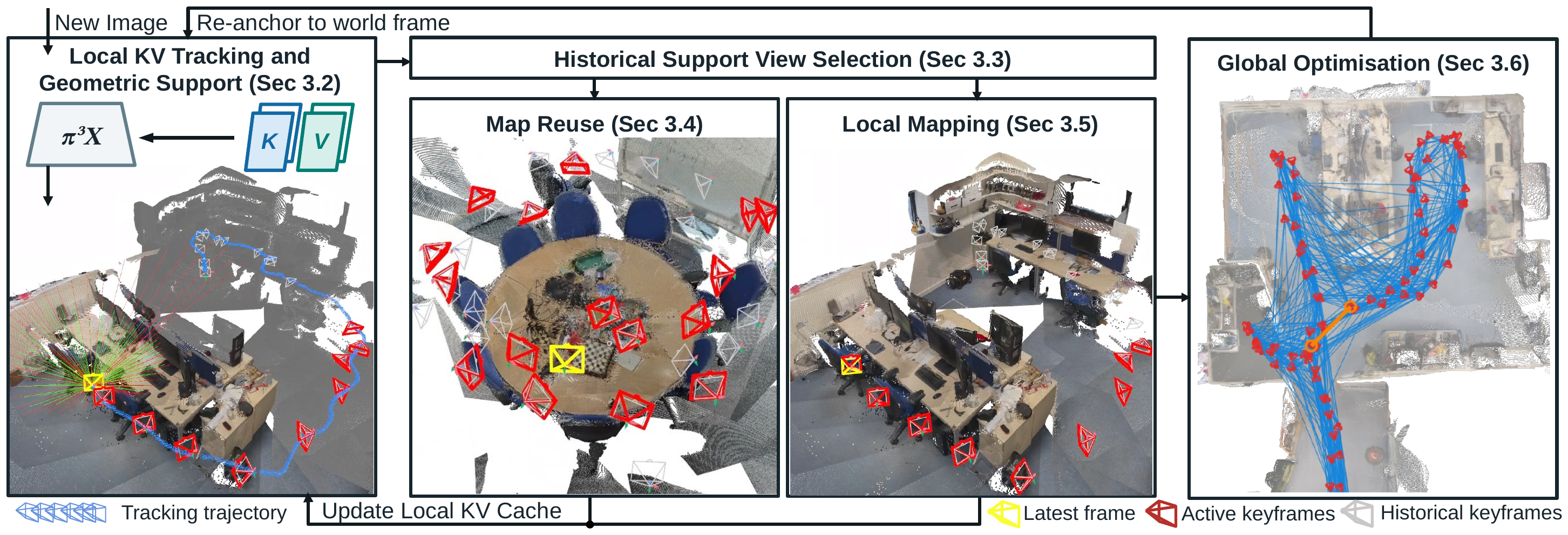}
    \caption{\textbf{System diagram of KV-SLAM.} Each frame queries the local KV cache using the off-the-shelf $\pi^3$X model for pose and dense geometry, with pointmap matches to active keyframes assessing geometric support. When support is insufficient, we select complementary historical keyframes. If their support is sufficient, a rebuilt and validated cache enables map reuse without adding a keyframe. Otherwise, the current frame becomes a keyframe and is jointly processed with the selected views for local mapping, fusing historical pointmaps and rebuilding the cache. Relative-pose constraints connect the new keyframe to its support views in the backend graph, whose global optimisation updates the local-to-world alignment for subsequent tracking.}
    \label{fig:overview}
\end{figure*}

\subsection{Geometric Foundation Models}

Geometric foundation models can jointly recover camera poses and 3D scene structure from images~\cite{zheng2026feedforwardreview,keetha2025mapanything,wang2026vggtomega}. DUSt3R~\cite{wang2024dust3r} predicts dense pointmaps from image pairs, while MASt3R~\cite{leroy2024mast3r} adds dense features for matching. Multi-view models such as VGGT~\cite{wang2025vggt}, $\pi^3$~\cite{wang2025pi3}, and Depth Anything 3~\cite{lin2025da3} jointly predict camera poses and geometry from larger sets of views.

These models typically process a given set of images offline with bidirectional attention. Reapplying them to a growing image history repeats inference on earlier views, while global attention increases computation and memory with the input size. Adapting them to real-time SLAM therefore requires bounded per-frame computation and memory as sequences grow.

\subsection{Streaming Models}

Streaming geometry models process images incrementally using causal attention or recurrent state~\cite{lan2026stream3r,wang20253d,cabon2025must3r}. StreamVGGT~\cite{zhuo2025streamvggt} uses causal attention and caches historical keys and values, while CUT3R~\cite{wang2025cut3r} updates a persistent recurrent state. These designs avoid reprocessing the full history, but their estimates can drift over long sequences. Retaining all historical tokens also increases memory and query costs. StreamVGGT~\cite{zhuo2025streamvggt} also explores fixed-window and recent-frame caching, while XStreamVGGT~\cite{su2026xstreamvggt} uses pruning and quantisation to bound its cache. LingBot-Map~\cite{chen2026geometric} combines fixed anchors and a recent-frame window with compact trajectory tokens, retaining long-range cues while reducing memory growth.

KV-Tracker~\cite{taher2025kv} takes a training-free approach. It runs bidirectional inference on reference images and caches their attention keys and values, allowing each incoming image to query the fixed cache for real-time pose tracking. Retaining all historical keyframes increases memory and query costs, although tracking often needs only relevant local observations.

\subsection{Geometric Foundation Model-Based SLAM}

In classical sparse SLAM, MonoSLAM~\cite{davison2007monoslam} jointly estimates poses and landmarks with an extended Kalman filter, while PTAM~\cite{klein2007ptam} separates tracking from keyframe mapping. ORB-SLAM~\cite{mur2015,campos2021orbslam3} tracks against covisibility-based local maps. For dense reconstruction, DTAM~\cite{newcombe2011dtam} estimates monocular depth, while BundleFusion~\cite{dai2017bundlefusion} combines global pose optimisation with RGB-D surface reintegration.

Foundation model-based SLAM brings powerful learned geometric priors into the SLAM pipeline. MASt3R-SLAM~\cite{murai2025mast3r} uses a learned two-view reconstruction and matching prior for tracking and mapping. VGGT-SLAM~\cite{maggio2025vggt}, VGGT-SLAM 2.0~\cite{maggio2025vggt-slam2}, and VGGT-Long~\cite{deng2025vggtlong} divide image sequences into overlapping groups, apply a multi-view geometry model to each group, and align the reconstructions into a global map. Group inference provides keyframe poses after the selected views have been processed, but does not by itself provide a pose for every incoming frame.

UniSim-SLAM~\cite{lee2026unisim} combines two-view keyframe tracking with periodic multi-view submaps, while SLAM-MER~\cite{piedade2026slam} uses sparse 3D--2D correspondences for tracking and a feed-forward model for mapping. These pipelines require separate inference and coordination, and may load additional models. The choice of views also affects multi-view reconstruction. AIM-SLAM~\cite{aimslam2026} adaptively selects informative keyframes, and $\mathrm{M}^3$~\cite{ren2026m3} combines retrieved historical views with recent observations. In this work, we propose a dense SLAM system that uses one frozen model for both localisation and mapping. It actively selects local mapping contexts from the global keyframe map to build a KV cache for tracking, and rebuilds the cache from historical frames for map reuse.

\section{Method}
\label{sec:method}

We provide an overview of KV-SLAM in Fig.~\ref{fig:overview}. The system combines local KV-cache tracking with a global keyframe map, selecting historical views for map reuse or local mapping when geometric support becomes insufficient, while a \(\mathrm{Sim}(3)\) pose graph maintains global consistency.

\subsection{Preliminaries}
\label{sec:method-preliminaries}
We use the frozen transformer-based $\pi^3$X multi-view geometry model~\cite{wang2025pi3,pi3xrelease}. Given a set of images, it predicts camera poses, camera-frame pointmaps and point confidences. We assume a generic central camera model~\cite{murai2025mast3r} and do not require camera intrinsics.

\begin{figure}[tb]
    \centering
    \includegraphics[width=\linewidth]{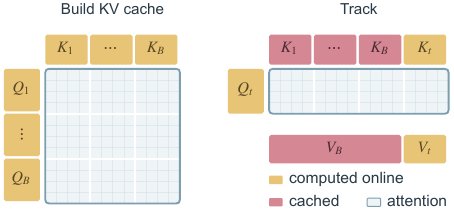}
    \caption{\textbf{KV-cache construction and tracking.} During cache construction, reference views are jointly processed using full bidirectional self-attention, and their keys and values are cached (left). During tracking, the current frame attends to both the cached reference keys and values and its own keys and values (right), while the reference cache remains fixed.}
    \label{fig:kv-cache}
\end{figure}

Let $B$ be a set of $N=|B|$ reference images $I_i\in\mathbb R^{H\times W\times3}$. The model jointly processes these images using bidirectional global attention. At each global-attention layer $\ell\in\mathcal L_G$, let $\mathbf Q_{B}^\ell$, $\mathbf K_{B}^\ell$ and $\mathbf V_{B}^\ell$ be the queries, keys and values concatenated across the views. As shown in Fig.~\ref{fig:kv-cache}, we store the keys and values from this inference as a KV cache,  following KV-Tracker~\cite{taher2025kv},
\begin{equation}
 \begin{aligned}
 \mathbf Y_{B}^\ell
 &=\operatorname{Attn}\!\left(\mathbf Q_{B}^\ell,
 \mathbf K_{B}^\ell,\mathbf V_{B}^\ell\right),\\
 \mathcal{KV}_{B}
 &=\left\{(\mathbf K_{B}^\ell,\mathbf V_{B}^\ell)
 \right\}_{\ell\in\mathcal L_G}.
 \end{aligned}
 \label{eq:method-kv-construction}
\end{equation}
Here $\operatorname{Attn}$ denotes scaled dot-product attention. The processed tokens are decoded into camera poses $T_{GC_i}\in\mathrm{SE}(3)$, pointmaps $P_i\in\mathbb R^{H\times W\times3}$, and confidence maps $w_i\in\mathbb R^{H\times W}$, where $G$ is the local coordinate frame of the cameras in $B$.

As illustrated in Fig.~\ref{fig:kv-cache}, we process each incoming image $I_t$ by letting its tokens attend to both the cached reference keys and values and those of the current image:
\begin{equation}
 \mathbf Y_t^\ell=\operatorname{Attn}\!\left(
 \mathbf Q_t^\ell,
 [\mathbf K_{B}^\ell,\mathbf K_t^\ell],
 [\mathbf V_{B}^\ell,\mathbf V_t^\ell]\right).
 \label{eq:method-kv-tracking}
\end{equation}
Here $\mathbf Q_t^\ell,\mathbf K_t^\ell,\mathbf V_t^\ell$ are computed from the current image tokens. The reference cache remains fixed, and the current frame's keys and values are not added to it. This approximates joint bidirectional inference without recomputing the reference tokens KV. The model then decodes the query frame tokens into a camera pose and corresponding dense geometry.

\subsection{Local KV Tracking and Geometric Support}
\label{sec:method-tracking}
\noindent\textbf{Local KV tracking.} Keyframe-based SLAM systems track against a local map~\cite{campos2021orbslam3}, suggesting that relevant local views can provide sufficient support for tracking. We therefore maintain a global keyframe map but construct the local KV cache $\mathcal{KV}_{A}$ from a bounded set of active keyframes $A$ (Eq.~\eqref{eq:method-kv-construction}). 

Each incoming frame queries $\mathcal{KV}_{A}$ as in Eq.~\eqref{eq:method-kv-tracking}, providing a pose and dense geometry for real-time tracking. 
We transform each predicted pose from the local frame $G$ into the world frame. We estimate the local-to-world similarity transform by applying Umeyama alignment~\cite{umeyama1991least} to the camera centres of the active keyframes $A$ in $G$ and in the global map. When these camera centres are nearly collinear, we instead estimate the transform from same-pixel 3D correspondences between the newly predicted and stored pointmaps of the active keyframes.
Graph optimisation updates this alignment, propagating backend corrections to subsequent world-frame tracking poses (Sec.~\ref{sec:method-graph}).

\noindent\textbf{Geometric support.} As the camera moves, the active keyframes and their local KV cache may no longer provide sufficient support for the current frame. We assess this support by matching the active keyframe pointmaps to the current tracking view's pointmap. 

Let $\Omega_t$ be the  pixels of the current frame. We use the iterative pointmap matching CUDA kernel and default matching thresholds from MASt3R-SLAM~\cite{murai2025mast3r}. A match is valid if the projection
converges and the matched points pass the 3D distance test. Let $U_{i\to t}\subseteq\Omega_t$ be the current-frame pixels reached by matches from keyframe $I_i$.
A keyframe pixel is confident if its predicted confidence is finite and at least $\tau_{\mathrm{conf}}$. Let $p_i$ be the fraction of confident keyframe pixels with matches, and $q_i=|U_{i\to t}|/|\Omega_t|$ the fraction of current-frame pixels reached by matches. For any reference set $B$, we define its joint coverage $c_t(B)$ and best pairwise support $b_t(B)$ as: 
\begin{equation}
 \begin{aligned}
 c_t(B)&=\frac{|\bigcup_{I_i\in B}U_{i\to t}|}{|\Omega_t|},\\
 b_t(B)&=\max_{I_i\in B}\min(p_i,q_i).
 \end{aligned}
 \label{eq:method-cache-support}
\end{equation}
The local KV cache provides insufficient support when no keyframe has strong pairwise support and either joint coverage or best pairwise support falls below its threshold:
\begin{equation}
 \begin{gathered}
 b_t(A)<\tau_{\mathrm{strong}}\quad\text{and}\\
 \bigl(c_t(A)<\tau_{\mathrm{cov}}\quad\text{or}\quad
 b_t(A)<\tau_{\mathrm{pair}}\bigr),
 \end{gathered}
 \label{eq:method-insufficient-support}
\end{equation}
where $\tau_{\mathrm{strong}}$, $\tau_{\mathrm{cov}}$ and $\tau_{\mathrm{pair}}$ are the thresholds for strong pairwise support, joint coverage and minimum pairwise support, respectively.

\subsection{Historical Support View Selection}
\label{sec:method-selection}
For a trackable frame with insufficient cache support, we select historical views as context for both map reuse and local mapping. We form a bounded candidate pool $\mathcal P_t\subseteq A\cup\mathcal R_t\cup\mathcal S_t$ by adding keyframes from $A$, $\mathcal R_t$, and $\mathcal S_t$ in that order, removing duplicates and stopping at $N_{\mathrm{pool}}$ candidates. Here, $\mathcal R_t$ contains the $k$ most recently committed keyframes, and $\mathcal S_t$ contains keyframes whose world-frame camera centres are within $r_{\mathrm{sp}}$ of the current camera centre. The budget $k$ is the maximum number of views in a local mapping inference. We match candidate pointmaps to the current view's pointmap and retain those covering a minimum fraction of its pixels as $\mathcal P_t^+$.

\begin{figure}[!t]
  \centering
  \includegraphics[width=\linewidth]{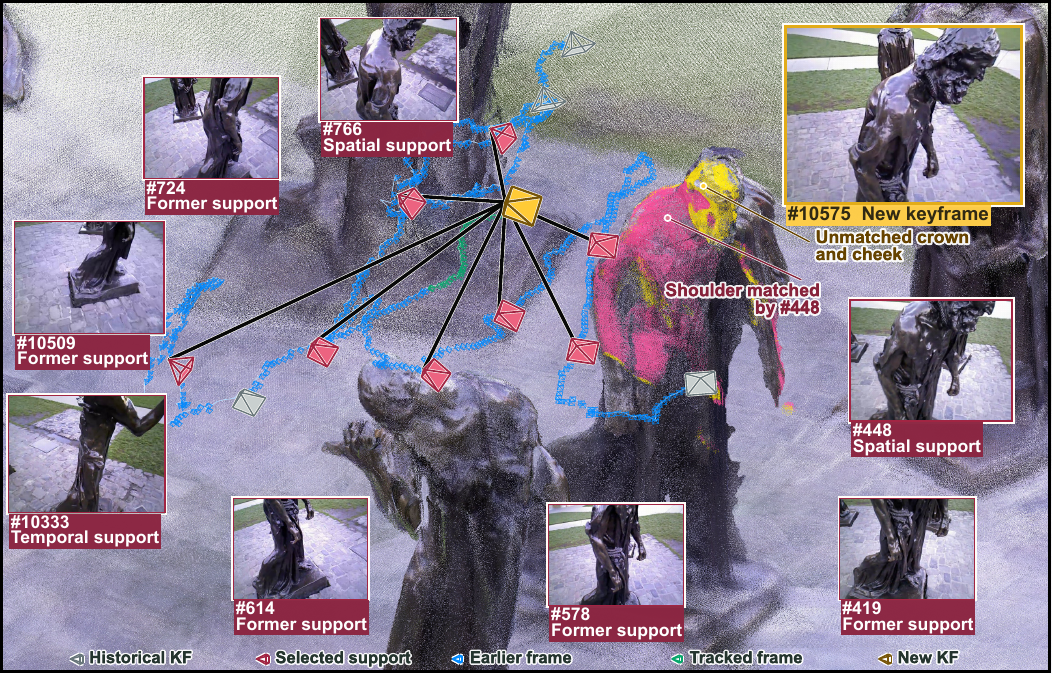}
  \caption{\textbf{Selecting support views for a new keyframe.} On revisiting the sculpture, KV-SLAM retrieves \#448 and \#766 from the first visit by spatial search. View \#448 matches the shoulder (pink), but the eight selected views leave parts of the head and cheek unmatched (yellow). Coverage falls below the reuse threshold, so KV-SLAM adds \#10575 and connects it to all eight supports (black edges).
  \label{fig:historical-view-selection}
  }
\end{figure}

As shown in Fig.~\ref{fig:historical-view-selection}, we select a subset of these candidates to provide complementary support for the current view. For a pixel $u\in\Omega_t$, let $a_i(u)$ be the highest positive confidence $w_i$ among pixels in keyframe $I_i$ with matches to $u$, or zero if no such match exists. The support of a set $B\subseteq\mathcal P_t^+$ is:
\begin{equation}
 F_t(B)=\sum_{u\in\Omega_t}\max_{I_i\in B}a_i(u),\qquad F_t(\varnothing)=0.
 \label{eq:method-support}
\end{equation}

Starting from $B=\varnothing$, we greedily add the candidate with the largest increase in $F_t$. After selecting at least $\lceil k/2\rceil - 1$ views, we stop when:
\begin{equation}
F_t(B)\geq\tau_{\mathrm{sel}}F_t(\mathcal P_t^+),
 \label{eq:method-selection-stop}
\end{equation}
where $\tau_{\mathrm{sel}}$ is the target fraction of the qualified pool's support. Selection also stops at $k-1$ historical views or when the qualified candidates are exhausted. If fewer than $\lceil k/2\rceil - 1$ views are selected, we supplement them with recently committed keyframes from the global map. We denote the selected historical support views by $H_t$.

\subsection{Map Reuse}
\label{sec:method-reuse}
We test whether the current view revisits a mapped region using $c_t(H_t)\geq\tau_{\mathrm{cov}}$ and $b_t(H_t)\geq\tau_{\mathrm{pair}}$. If both conditions hold, we attempt map reuse. Otherwise, we perform local mapping (Sec.~\ref{sec:method-mapping}).

If the selected support views $H_t$ indicate a revisit, we jointly process their images to build a candidate local KV cache $\mathcal{KV}_{H_t}$ (Eq.~\eqref{eq:method-kv-construction}). We align the cache to the map and re-track the current frame to verify geometric support. If validation succeeds, we update the local KV cache and set $A\leftarrow H_t$ without adding a keyframe or graph node. If validation fails, we proceed to local mapping.

\subsection{Local Mapping}
\label{sec:method-mapping}
When the selected historical views do not provide sufficient geometric support, we enter local mapping and treat the current frame $I_t$ as a new keyframe. We jointly process it with the selected support views $H_t$ using bidirectional attention to produce a new local KV cache for subsequent tracking (Eq.~\eqref{eq:method-kv-construction}). These views provide complementary context for predicting the new keyframe's pose and geometry. After a successful mapping update, we commit $I_t$ as a keyframe, set $A\leftarrow H_t\cup\{I_t\}$, and add relative pose measurements to the keyframe graph (Sec.~\ref{sec:method-graph}). We fuse the newly predicted historical-view pointmaps with their stored geometry as described below.

\noindent\textbf{Pointmap fusion.} For a historical keyframe $I_i\in H_t$, let $P_i,w_i$ be its stored camera-frame pointmap and confidence, and $P_i^{\mathrm{new}},w_i^{\mathrm{new}}$ the new predictions. We estimate the scale $s_i$ as the weighted median of  same-pixel depth ratios $P_i^z(u)/P_i^{\mathrm{new},z}(u)$, with weights $\sqrt{w_i(u)w_i^{\mathrm{new}}(u)}$, where $z$ denotes depth. For point pairs that agree in depth and ray direction, we update the pointmap by a running weighted average, as in MASt3R-SLAM~\cite{murai2025mast3r}:
\begin{equation}
 \begin{aligned}
 P_i(u)&\leftarrow\frac{W_i(u)P_i(u)+w_i^{\mathrm{new}}(u)s_iP_i^{\mathrm{new}}(u)}
 {W_i(u)+w_i^{\mathrm{new}}(u)},\\
 W_i(u)&\leftarrow W_i(u)+w_i^{\mathrm{new}}(u).
 \end{aligned}
 \label{eq:method-pointmap-fusion}
\end{equation}
Here $W_i$ is the accumulated confidence weight. We update the stored confidence $w_i$ as the mean confidence of the accepted observations.

\begin{figure}[!htbp]
    \centering
    \includegraphics[width=\linewidth]{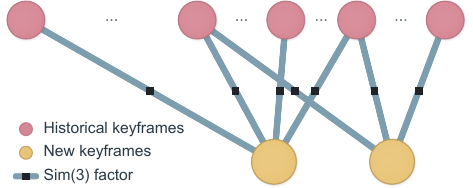}
    \caption{\textbf{Factor graph construction.} Each new keyframe (yellow) connects to its selected historical supports (red) through $\mathrm{Sim}(3)$ factors (black squares on blue edges). Inference-scale variables and priors are omitted.}
    \label{fig:support-graph}
\end{figure}

\subsection{Global Optimisation}
\label{sec:method-graph}
Each keyframe $I_i$ has a camera-to-world transform $S_i\in\mathrm{Sim}(3)$. Mapping inference $w$ predicts local camera poses $T_{GC_i}^w$ and forms an edge $Z_{it}^w=(T_{GC_i}^w)^{-1}T_{GC_t}^w$ between each selected view $I_i\in H_t$ and the new keyframe $I_t$.  Fig.~\ref{fig:support-graph} illustrates these mapping connections.

For loop closure, SALAD~\cite{izquierdo2024salad} retrieves up to three candidate pairs with descriptor distance below $\tau_{\mathrm{ret}}$. We skip pairs that are already connected or fewer than $k$ keyframes apart. We also suppress candidates within $k$ keyframes of an accepted loop candidate. For each pair, two-view inference predicts poses and pointmaps. We verify the pointmaps in both directions, requiring the matched-reference and unique-target fractions to be at least $\tau_{\mathrm{loop}}$ in each direction (Sec.~\ref{sec:method-tracking}). The first verified pair adds a loop edge.

For inference $w$, we fix $\gamma_{wi}$ to the confidence-weighted median of ratios of stored depths to newly predicted depths at the same pixels of keyframe $i$. Each mapping or loop measurement $Z_{ij}^w$ gives:
\begin{equation}
 r_{ij}^w=\operatorname{Log}\!\left[(Z_{ij}^w)^{-1}
 \bigl(S_iD(\gamma_{wi}\beta_w)\bigr)^{-1}
 S_jD(\gamma_{wj}\beta_w)\right].
 \label{eq:method-graph-residual}
\end{equation}
Here $D(s)$ is pure scaling, and $\beta_w$ converts camera-motion units to pointmap units. We jointly optimise $S_i$ and $\log\beta_w$ using Levenberg--Marquardt in GTSAM, with Huber-weighted residuals. Priors constrain the first keyframe to its initial pose and regularise $\log\beta_w$ towards zero. The solver runs every $N_{\mathrm{opt}}$ keyframes and after each accepted loop closure, with a final solve for any pending updates at sequence end.

\section{Experiments}
\label{sec:experiments}

\begin{figure*}[t]
    \centering
    \begin{minipage}{0.75\textwidth}
    \raisebox{-0.5\height}{\includegraphics[width=0.495\linewidth,trim=65 170 50 170,clip]{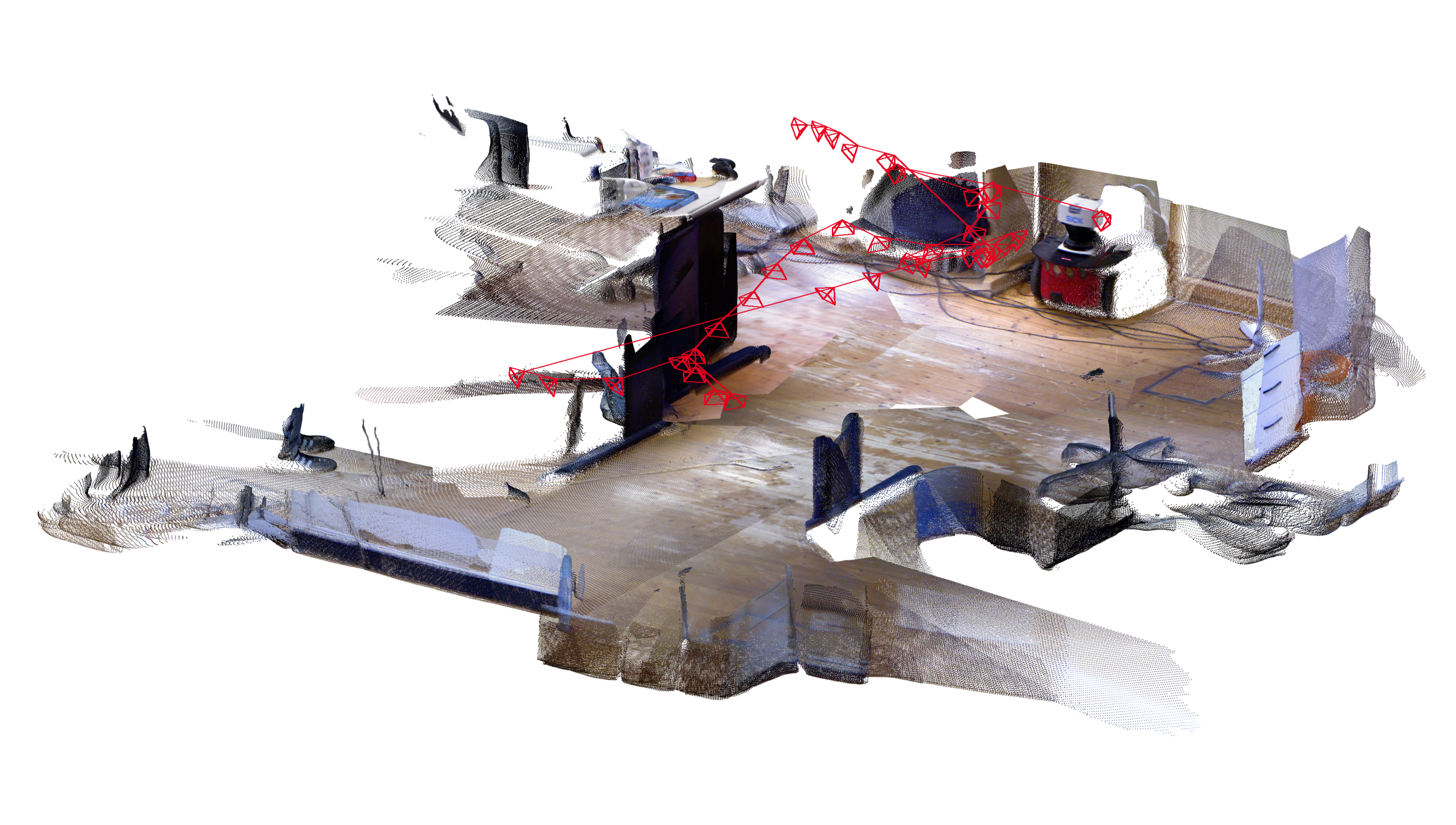}}\hfill
    \raisebox{-0.5\height}{\includegraphics[width=0.495\linewidth]{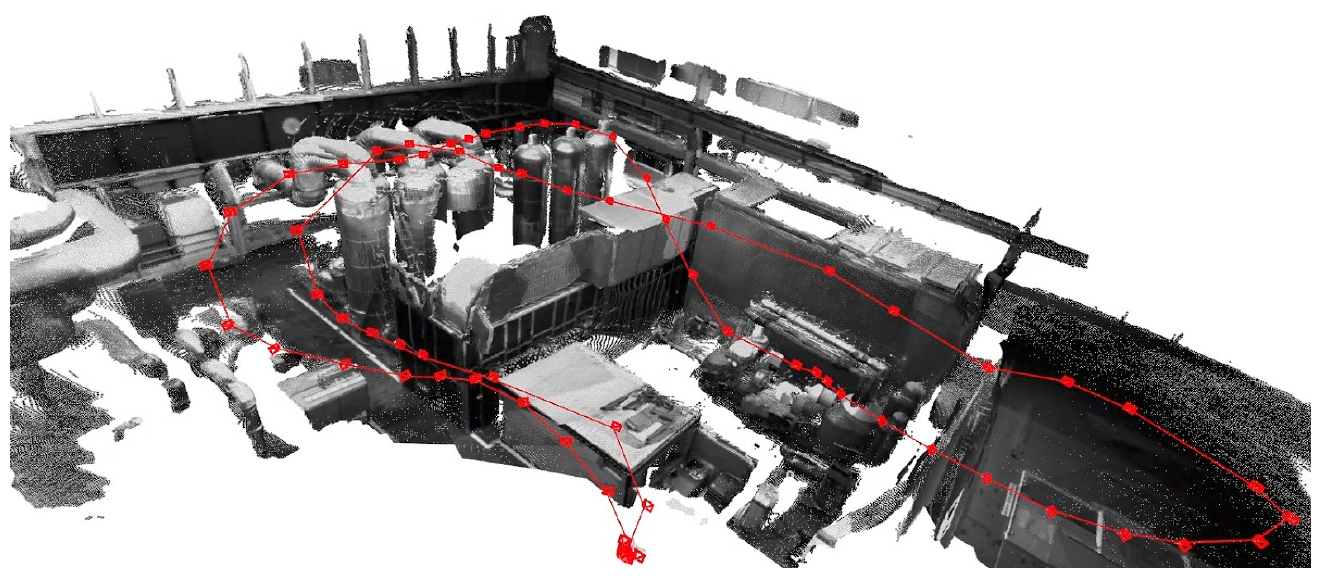}}

    \vspace{-4pt}
    \raisebox{-0.5\height}{\includegraphics[width=0.55\linewidth,trim=25 30 20 15,clip]{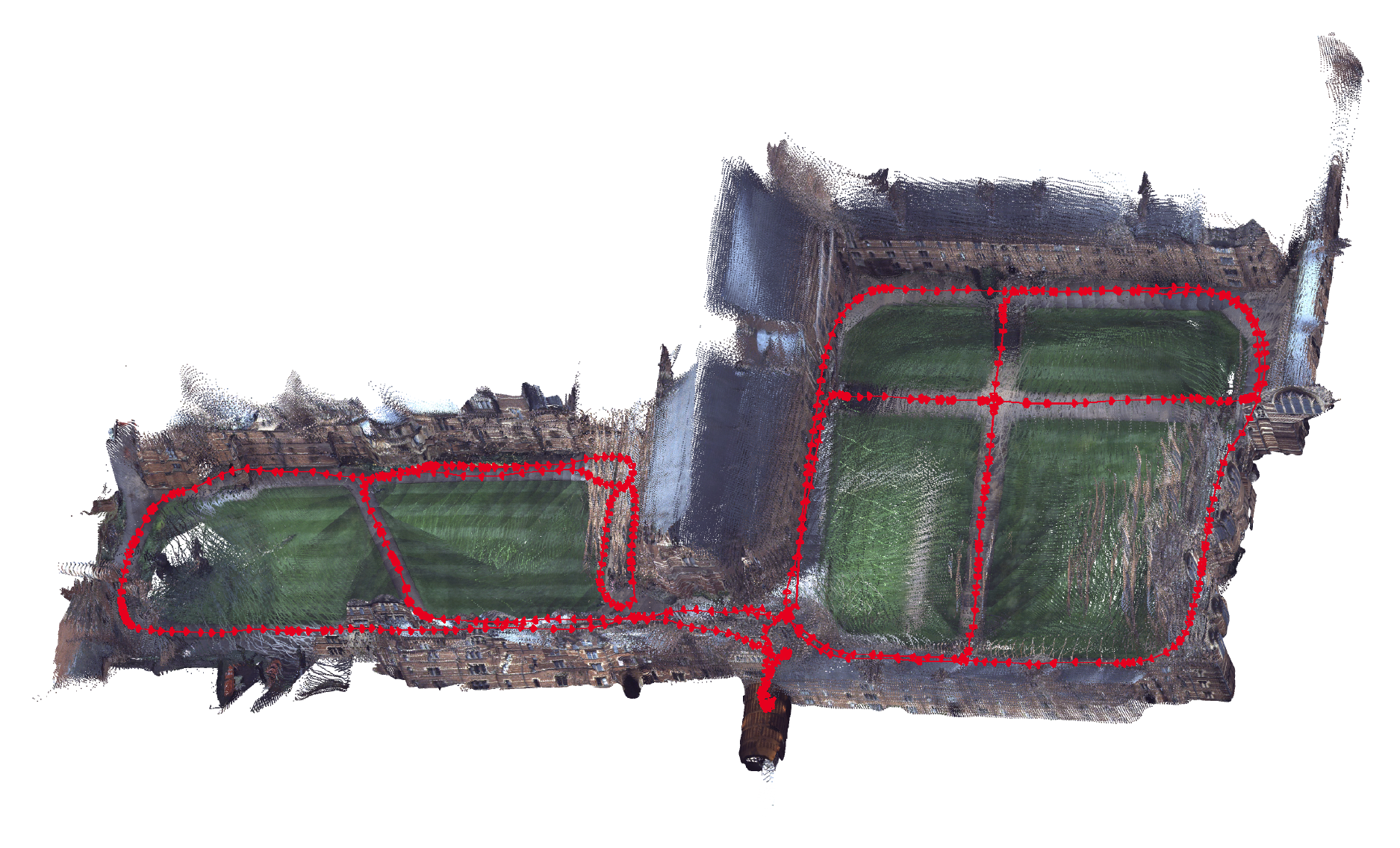}}\hfill
    \raisebox{-0.5\height}{\includegraphics[width=0.44\linewidth]{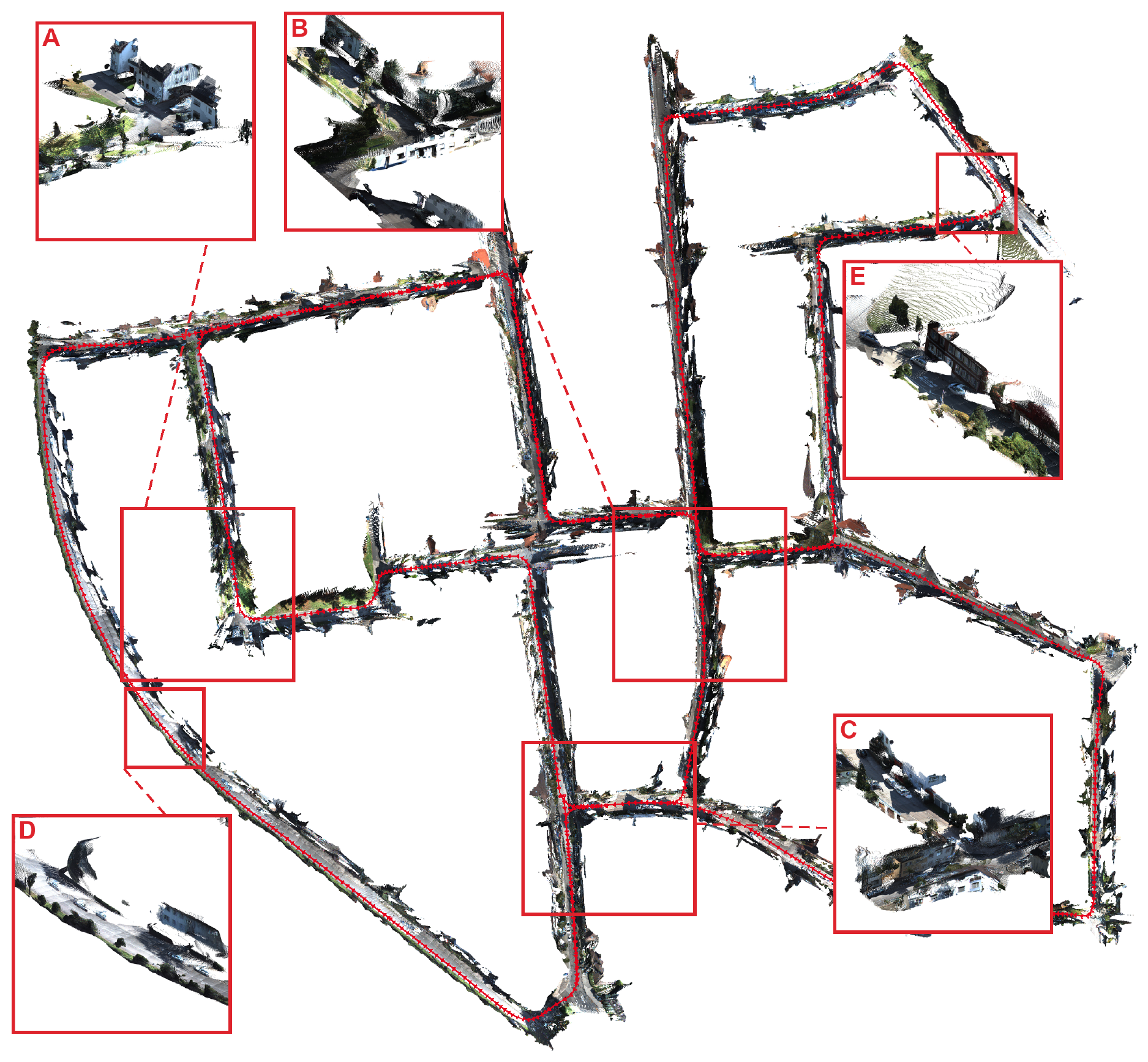}}
    \end{minipage}
    \captionsetup{skip=0pt}
    \caption{Reconstructions and trajectories on the TUM RGB-D fr1/floor, EuRoC MH04, Oxford Spires Keble College 04, and KITTI 00 sequences, from top left to bottom right.}
    \label{fig:qualitative-reconstruction}
\end{figure*}

\noindent\textbf{Benchmarks.} We evaluate monocular SLAM without camera calibration on real-world datasets. For indoor localisation, we use TUM RGB-D~\cite{sturm2012benchmark}, 7-Scenes~\cite{shotton2013scene}, and EuRoC~\cite{burri2016euroc}. For large-scale outdoor localisation, we use KITTI~\cite{geiger2012kitti} and Oxford Spires~\cite{tao2025oxfordspires}. For geometry evaluation, we use the EuRoC Vicon room sequences, which provide 3D structure scans, and 7-Scenes, which provides depth camera measurements.

\noindent\textbf{Experimental Setup.} We run our system on a desktop with an Intel Core i9-14900KF and a single NVIDIA GeForce RTX 4090.
Our system uses the pretrained, frozen $\pi^3$X model~\cite{wang2025pi3,pi3xrelease} and uses a $308^2$-pixel input budget, with image dimensions adjusted to multiples of 14. 
On EuRoC and Oxford Spires, we use undistorted images but do not give calibration to the rest of the pipeline.
Baselines use their individual default input image resolutions.

\noindent\textbf{Baselines.} We compare against methods with different approaches. DROID-SLAM~\cite{teed2021droid} provides a learned dense SLAM with bundle adjustment. MASt3R-SLAM~\cite{murai2025mast3r} tests the use of a two-view reconstruction prior in a real-time SLAM system, while VGGT-SLAM~2.0~\cite{maggio2025vggt-slam2} and VGGT-Long~\cite{deng2025vggtlong} provide comparisons with multi-view reconstruction and alignment across submaps or chunks. We also integrate $\pi^3$X~\cite{wang2025pi3,pi3xrelease} into the VGGT-SLAM~\cite{maggio2025vggt} pipeline to create $\pi^3$X-SLAM, a controlled baseline that separates the contribution of our system from that of its backbone. LingBot-Map~\cite{chen2026geometric} and the LoGeR~\cite{zhang2026loger} provide comparisons with learned streaming geometry reconstruction.

\definecolor{bestgreen}{HTML}{C6FFB3}
\definecolor{secondgreen}{HTML}{E1F8D9}
\definecolor{thirdyellow}{HTML}{FFF9C4}
\newcommand{\bestscore}[1]{\textbf{#1}}
\newcommand{\secondscore}[1]{\underline{#1}}
\newcommand{\thirdscore}[1]{#1}

\subsection{Camera Pose Estimation}
\label{sec:camera-pose-estimation}

For all datasets, we use Sim(3) trajectory alignment to the ground truth and report the RMSE of the absolute trajectory error (ATE) in metres.

\begin{table}[t]
\centering
\caption{Average Absolute Trajectory Error (ATE, m) on TUM RGB-D, 7-Scenes and Euroc.}
\label{tab:ate-indoor}
\label{tab:ate-indoor-tum}
\label{tab:ate-indoor-7scenes}
\label{tab:ate-indoor-euroc}
\setlength{\tabcolsep}{2pt}
\renewcommand{\arraystretch}{0.9}
\fontsize{8}{9.6}\selectfont
\setlength{\aboverulesep}{1pt}
\setlength{\belowrulesep}{1pt}
\begin{tabular*}{\linewidth}{@{}l@{\extracolsep{\fill}}ccc@{}}
\toprule
Method & TUM RGB-D & 7-Scenes & EuRoC \\
\midrule
DROID-SLAM~\cite{teed2021droid} & 0.130 & 0.073 & 0.805 \\
MASt3R-SLAM~\cite{murai2025mast3r} & 0.060 & \underline{0.066} & 0.167 \\
$\pi^3$X-SLAM & 0.091 & 0.072 & 1.660 \\
VGGT-SLAM~2.0~\cite{maggio2025vggt-slam2} & \underline{0.037} & 0.068 & \underline{0.152} \\
VGGT-Long~\cite{deng2025vggtlong} & 0.083 & 0.089 & 0.440 \\
LingBot-Map~\cite{chen2026geometric} & 0.045 & 0.077 & 0.607 \\
LoGeR~\cite{zhang2026loger} & 0.087 & 0.076 & 1.113 \\
\textbf{Ours} & \textbf{0.030} & \textbf{0.045} & \textbf{0.098} \\
\bottomrule
\end{tabular*}
\end{table}

\noindent\textbf{Indoor scenes.}
As shown in Tab.~\ref{tab:ate-indoor-tum}, KV-SLAM achieves the lowest average ATE on TUM RGB-D, 7-Scenes, and EuRoC. Per-sequence results for datasets are provided in the appendix. On EuRoC, we reduce average ATE by 36\% relative to VGGT-SLAM~2.0, the most accurate baseline. The high accuracy extends across the Vicon rooms and machine hall, with first- or second-place results on ten of the eleven sequences.

\begin{table}[t]
\centering
\caption{Average Absolute trajectory error (ATE, m) on KITTI and Oxford Spires.}
\label{tab:ate-outdoor}
\setlength{\tabcolsep}{2pt}
\renewcommand{\arraystretch}{0.9}
\fontsize{8}{9.6}\selectfont
\setlength{\aboverulesep}{1pt}
\setlength{\belowrulesep}{1pt}
\begin{tabular*}{\linewidth}{@{}l@{\extracolsep{\fill}}cc@{}}
\toprule
Method & KITTI & Oxford Spires \\
\midrule
DROID-SLAM~\cite{teed2021droid} & 133.64 & 30.05 \\
MASt3R-SLAM~\cite{murai2025mast3r} & 112.07 & 19.90 \\
$\pi^3$X-SLAM & 221.68 & 26.02 \\
VGGT-SLAM~2.0~\cite{maggio2025vggt-slam2} & 54.78 & 9.68 \\
VGGT-Long~\cite{deng2025vggtlong} & 25.69 & 10.95 \\
LingBot-Map~\cite{chen2026geometric} & 34.46 & 8.62 \\
LoGeR~\cite{zhang2026loger} & \underline{25.40} & \underline{6.58} \\
\textbf{Ours} & \textbf{15.43} & \textbf{2.67} \\
\bottomrule
\end{tabular*}
\end{table}

\noindent\textbf{Large-scale outdoor scenes.}
As shown in Tab.~\ref{tab:ate-outdoor}, KV-SLAM reduces average ATE by 39\% on KITTI and 59\% on Oxford Spires compared with LoGeR, the best baseline on both datasets. Per-sequence results for both datasets are provided in the appendix. On Oxford Spires Keble College 05, which includes challenging indoor--outdoor transitions over 10k frames, ATE is 1.40 m. The gains over $\pi^3$X-SLAM on Oxford show that our SLAM design makes more effective use of the same frozen backbone.

\subsection{Dense Reconstruction}
\label{sec:dense-reconstruction}

We evaluate dense reconstruction on the EuRoC Vicon room sequences and 7-Scenes seq-01. For EuRoC, we align the estimated trajectory to the Vicon ground truth and apply the same transformation to the reconstructed cloud. For 7-Scenes, we build the reference cloud by backprojecting depth images with dataset poses and align the reconstruction via ICP, as RGB–depth extrinsics are unavailable.

We report nearest-neighbour RMSE for accuracy (estimate to reference) and completion (reference to estimate), using a 0.5 m distance threshold and averaging across sequences. Chamfer distance is the average of the two metrics.

\begin{table}[t]
\centering
\caption{Reconstruction Evaluation on 7-Scenes and EuRoC in cm.}
\label{tab:reconstruction}
\setlength{\tabcolsep}{4pt}
\fontsize{6.8}{8}\selectfont
\renewcommand{\arraystretch}{0.8}
\begin{tabular*}{\columnwidth}{@{\extracolsep{\fill}}lcccccc@{}}
\toprule
& \multicolumn{3}{c}{7-Scenes} & \multicolumn{3}{c}{EuRoC} \\
\cmidrule(lr){2-4}\cmidrule(lr){5-7}
\multicolumn{1}{c}{Method} & Acc. & Comp. & Chamfer & Acc. & Comp. & Chamfer \\
\midrule
DROID-SLAM~\cite{teed2021droid} & \secondscore{3.87} & 13.02 & 8.44 & 40.15 & 44.08 & 42.11 \\
MASt3R-SLAM~\cite{murai2025mast3r} & 4.78 & 5.65 & 5.22 & 8.54 & 7.93 & \secondscore{8.23} \\
$\pi^3$X-SLAM & 5.68 & 7.89 & 6.78 & 25.54 & 24.02 & 24.78 \\
VGGT-SLAM~2.0~\cite{maggio2025vggt-slam2} & \bestscore{3.62} & 8.70 & 6.16 & \secondscore{7.14} & 14.08 & 10.61 \\
VGGT-Long~\cite{deng2025vggtlong} & 4.61 & 7.65 & 6.13 & 18.48 & 19.35 & 18.91 \\
LingBot-Map~\cite{chen2026geometric} & 5.93 & 4.05 & 4.99 & 23.49 & \secondscore{7.74} & 15.61 \\
LoGeR~\cite{zhang2026loger} & 5.61 & \bestscore{3.28} & \secondscore{4.45} & 32.02 & 27.86 & 29.94 \\
\textbf{Ours} & 4.50 & \secondscore{3.77} & \bestscore{4.13} & \bestscore{7.08} & \bestscore{6.92} & \bestscore{7.00} \\
\bottomrule
\end{tabular*}
\end{table}

Tab.~\ref{tab:reconstruction} shows that KV-SLAM achieves the lowest Chamfer distance on 7-Scenes and the lowest errors in all three metrics on EuRoC. 
On EuRoC, its $7.00$ cm Chamfer distance is $15\%$ lower than MASt3R-SLAM. With the same $\pi^3$X backbone, KV-SLAM reduces Chamfer distance from $\pi^3$X-SLAM’s $6.78$ cm to $4.13$ cm on 7-Scenes.

\subsection{Qualitative Results}

Fig.~\ref{fig:qualitative-reconstruction} shows reconstructions and trajectories across environments ranging from small indoor scenes to large-scale outdoor scenes.

\begin{figure}[t]
    \centering
    \includegraphics[width=0.95\linewidth]{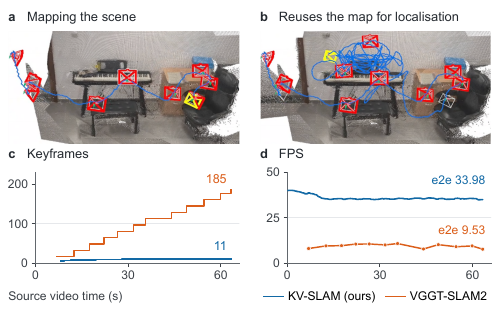}
    \caption{KV-SLAM maps the scene on the first visit and reuses the map for localisation during subsequent irregular camera motion within the mapped region. Its keyframe count stabilises, while VGGT-SLAM~2.0 continues adding keyframes.
    }
    \label{fig:piano-map-reuse}
\end{figure}

As shown in Fig.~\ref{fig:piano-map-reuse}, we demonstrate that KV-SLAM can reuse the map built on the first visit for localisation during subsequent irregular camera motion within the mapped region.
When historical support views provide sufficient geometric support, localisation continues without adding keyframes.
The keyframe count stabilises at 11, whereas VGGT-SLAM~2.0 continues adding keyframes and reaches 185.
KV-SLAM processes the full sequence at 33.98 FPS end to end, supporting efficient localisation without continued keyframe growth.

\subsection{Analysis}
\subsubsection{Computation Analysis}

\begin{figure}[t]
    \centering
    \includegraphics[width=\linewidth]{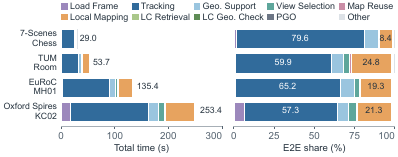}
    \caption{Runtime breakdown for representative datasets. LC denotes loop closure, Geo.\ denotes geometric, and PGO denotes pose graph optimisation.}
    \label{fig:runtime-breakdown}
\end{figure}

As illustrated in Fig.~\ref{fig:runtime-breakdown}, tracking and local mapping dominate computation, accounting for 57.3--79.6\% and 8.4--24.8\% of end-to-end time, respectively. Higher mapping and pose graph optimisation shares coincide with more frequent keyframe insertion, which requires more mapping updates and graph maintenance. 
Historical support view selection takes 0.6--4.8\%, while map reuse contributes little in these exploration-dominated sequences with few revisits. Loop-closure retrieval, geometric verification and pose graph optimisation together account for less than 1.8\%. Frame loading takes a larger share on KC02 (6.6\%), reflecting the higher cost of decoding and resizing its large images.

\begin{table}[t]
\centering
\captionsetup{skip=2pt}
\caption{End-to-end frame rate (FPS).}
\label{tab:end-to-end-fps}
\setlength{\tabcolsep}{4pt}
\scriptsize
\begin{tabular*}{\columnwidth}{@{\extracolsep{\fill}}lccccc@{}}
\toprule
    & TUM & 7-Scenes & EuRoC & KITTI & Oxford \\
\midrule
FPS & 29.5 & 34.9 & 26.6 & 8.0 & 20.7 \\
\bottomrule
\end{tabular*}
\end{table}

As shown in Tab.~\ref{tab:end-to-end-fps}, KV-SLAM achieves 34.9 FPS on 7-Scenes, 29.5 FPS on TUM, and 26.6 FPS on EuRoC, demonstrating real-time performance. It reaches 20.7 FPS on Oxford, demonstrating real-time capability on long outdoor sequences. KITTI's fast motion and large parallax require much more frequent keyframe insertion, yielding the lowest FPS. Larger graphs can also increase optimisation cost.

\begin{figure*}[t]
    \centering
    \includegraphics[width=\linewidth]{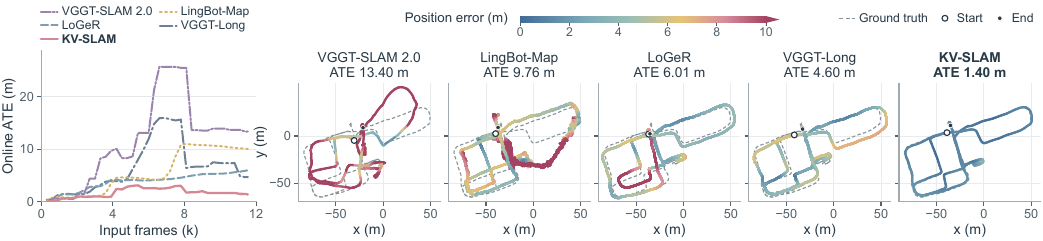}
    \captionsetup{skip=3pt}
    \caption{Online ATE and final trajectories on the Oxford Spires Keble College 05 sequence. Left: online ATE comparison. Right: final trajectories coloured by position error.}
    \label{fig:kc05-ate}
\end{figure*}

\subsubsection{Online Trajectory Accuracy}
We evaluate online ATE on the Oxford Spires KC05 sequence. Every 300 input frames, we recompute ATE using each method’s current keyframe pose estimates.
As shown in Fig.~\ref{fig:kc05-ate}, baselines show larger error accumulation, whereas KV-SLAM maintains relatively low and stable ATE.
Local mapping connects new keyframes to selected historical supports, providing constraints that help maintain trajectory consistency.
Loop closure substantially improves the trajectories of VGGT-Long and VGGT-SLAM 2.0 but does not close the gap to our method. Our method also benefits from the same loop closure event and achieves the lowest final ATE.

\subsubsection{Ablation Study}
\begin{table}[t]
\centering
\captionsetup{skip=2pt}
\caption{Ablation of support view selection and loop closure (LC). Absolute trajectory error (ATE, m).}
\label{tab:ablations}
\label{tab:support-selection-ablation}
\label{tab:ablation-lc-reuse}
\setlength{\tabcolsep}{1.5pt}
\scriptsize
\begin{tabular*}{\columnwidth}{@{\extracolsep{\fill}}lcccc@{}}
\toprule
\multirow{2}{*}{Dataset} & \multicolumn{2}{c}{Fixed window} & \multirow{2}{*}{w/o LC} & \multirow{2}{*}{Ours} \\
\cmidrule(lr){2-3}
 & $k=8$ & $k=16$ & & \\
\midrule
TUM      & 0.035 & 0.040 & \textbf{0.030} & \textbf{0.030} \\
7-Scenes & 0.048 & 0.046 & \textbf{0.045} & \textbf{0.045} \\
EuRoC    & 0.220 & 0.242 & 0.128 & \textbf{0.098} \\
\bottomrule
\end{tabular*}
\end{table}

\noindent\textbf{Historical support view selection.} With $k=16$, our method selects up to $k-1=15$ support views, stopping once the support target is met and at least $\lceil k/2\rceil - 1 = 7$ views are selected. We compare against fixed windows with $k=8$ and $k=16$, which use the latest $k-1$ committed keyframes as support views. As shown in Tab.~\ref{tab:support-selection-ablation}, our method achieves lower average ATE on all three datasets. This suggests the benefit of combining complementary view selection with adaptive stopping.

\noindent\textbf{Loop closure.} Tab.~\ref{tab:ablation-lc-reuse} shows the largest accuracy gain on EuRoC, where loop closure reduces average ATE from 0.128 to 0.098 m. On TUM and 7-Scenes, ATE remains unchanged at the reported precision.
In such small-scale scenes, local mapping may already provide sufficient constraints through selected support keyframes, limiting the benefit of additional loop closure.

\noindent\textbf{Map reuse.} Map reuse is designed to limit redundant mapping and keyframe growth in mapped regions. As shown in Tab.~\ref{tab:map-reuse-ablation}, on TUM, the keyframe count decreases by 5.3\%, while FPS increases by 3.9\%. On 7-Scenes, keyframes decrease by 1.1\% and FPS increases by 5.1\%. On EuRoC, ATE increases by 0.004 m, with 6.0\% fewer keyframes and 3.9\% higher FPS.
Map reuse primarily targets repeated observations of mapped regions, so its benefits are more directly reflected in keyframe growth and runtime than in trajectory accuracy.
Fig.~\ref{fig:piano-map-reuse} shows continued localisation without adding keyframes during sustained revisits to mapped regions.

\begin{table}[t]
\centering
\captionsetup{skip=2pt}
\caption{Ablation of map reuse. Absolute trajectory error (ATE, m), total keyframes, and average FPS.}
\label{tab:map-reuse-ablation}
\setlength{\tabcolsep}{1pt}
\scriptsize
\begin{tabular*}{\columnwidth}{@{\extracolsep{\fill}}lccccccccc@{}}
\toprule
\multirow{2}{*}{Method} & \multicolumn{3}{c}{TUM} & \multicolumn{3}{c}{7-Scenes} & \multicolumn{3}{c}{EuRoC} \\
\cmidrule(lr){2-4}\cmidrule(lr){5-7}\cmidrule(lr){8-10}
 & ATE $\downarrow$ & KFs & FPS $\uparrow$ & ATE $\downarrow$ & KFs & FPS $\uparrow$ & ATE $\downarrow$ & KFs & FPS $\uparrow$ \\
\midrule
w/o map reuse & \textbf{0.030} & 245 & 28.37 & \textbf{0.045} & 88 & 33.24 & \textbf{0.094} & 850 & 25.55 \\
Ours & \textbf{0.030} & \textbf{232} & \textbf{29.49} & \textbf{0.045} & \textbf{87} & \textbf{34.95} & 0.098 & \textbf{799} & \textbf{26.55} \\
\bottomrule
\end{tabular*}
\end{table}

\section{Limitations and Future Work} Although we fuse pointmaps, overlapping reconstructions can still exhibit layered surfaces or ghosting, and our system does not optimise the dense map. A promising direction is to make pointmaps globally consistent in 3D while preserving the coherent and reliable structure provided by the learned prior. Our system also demonstrates map reuse capabilities similar to those of traditional SLAM systems. A natural next step is to combine maps built at different times for incremental multi-session SLAM. Another direction is to integrate information from other sensing modalities into the framework.

\section{Conclusion}

We have presented KV-SLAM, a real-time monocular dense SLAM system built around flexible KV caching and a pretrained multi-view geometry model. By selecting keyframes to maintain a local KV-cache, our system supports real-time tracking, dense mapping, and reuse of previously mapped regions. Experiments on indoor and outdoor datasets show accurate camera pose estimation across scenes ranging from rooms to kilometer-scale trajectories, while reaching approximately 35 FPS end-to-end real-time performance on 7-Scenes.

\clearpage

{
    \small
    \bibliographystyle{ieeenat_fullname}
    \bibliography{main,prior-art}
}

\onecolumn
\begin{center}
    \Large\bfseries Supplementary Material
\end{center}
\section{Qualitative Comparisons}
\label{sec:supp-qualitative-reconstructions}
We compare our point clouds with those of VGGT-SLAM~2.0~\cite{maggio2025vggt-slam2} indoors and LoGeR~\cite{zhang2026loger} outdoors, where we overlay the camera trajectories so the long routes are easy to follow.
In our map, the chair back hides the teddy bear's face (Fig.~\ref{fig:supp-tum-map-views}) and the desk and laptop have sharp edges (Fig.~\ref{fig:supp-room-map-view}). In VGGT-SLAM~2.0, the face shows through and the edges appear doubled.\par

\newcommand{\kvqualview}[3]{%
  \noindent\begin{minipage}{\textwidth}
    \centering
    \captionsetup{type=figure,skip=2pt}
    \includegraphics[width=0.92\linewidth,height=0.243\textheight,keepaspectratio]{#1}
    \caption{#2}\label{#3}
  \end{minipage}\par
}

\begingroup
\kvqualview{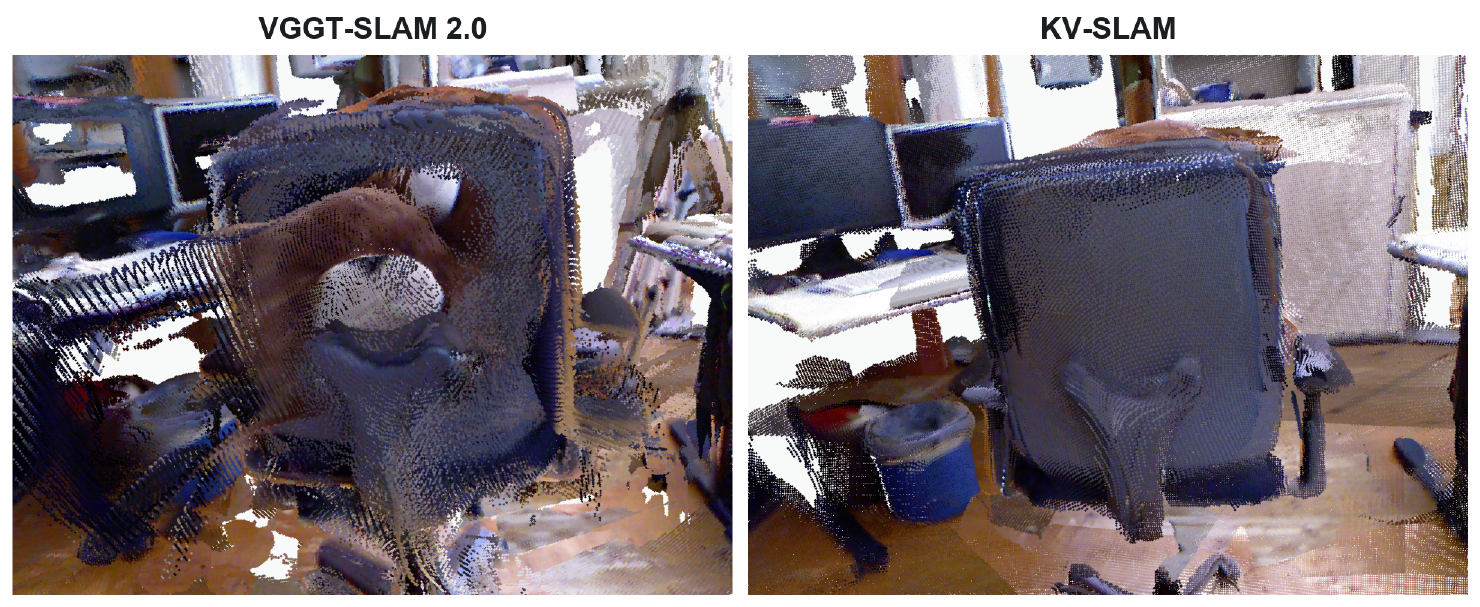}{TUM RGB-D, \texttt{fr1/teddy}, frame~583.}{fig:supp-tum-map-views}
\smallskip
\kvqualview{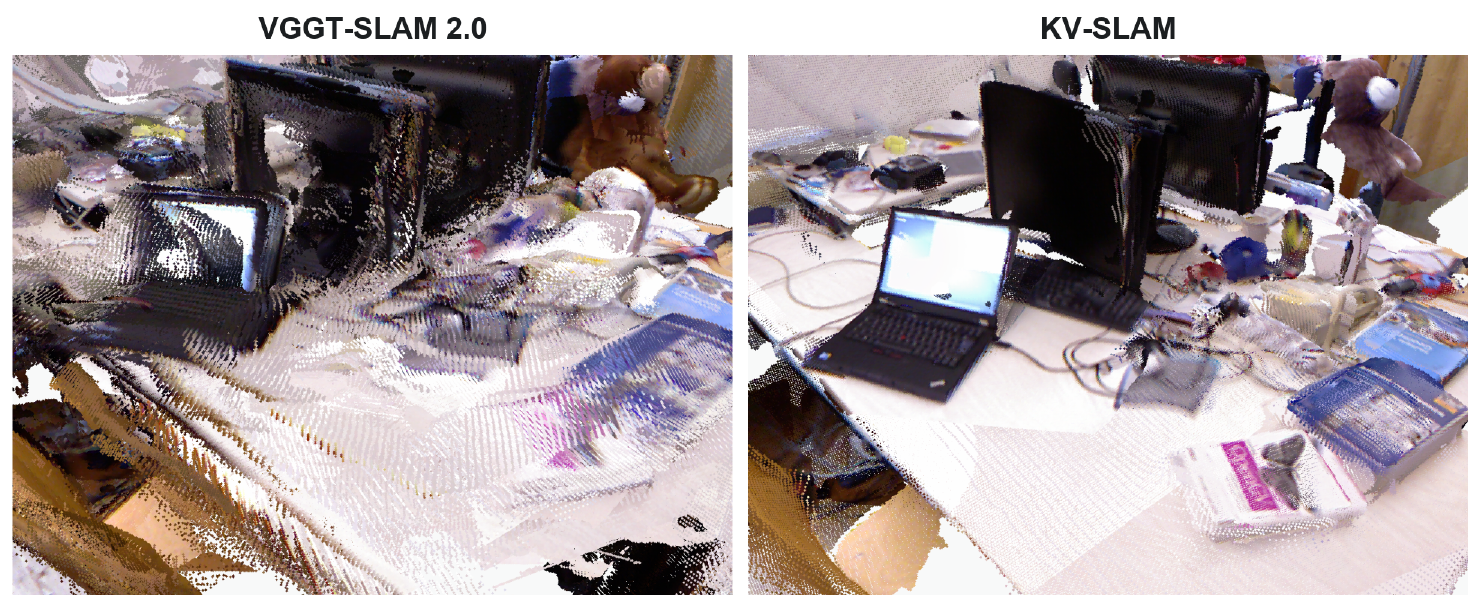}{TUM RGB-D, \texttt{fr1/room}, frame~1089.}{fig:supp-room-map-view}
\smallskip
\kvqualview{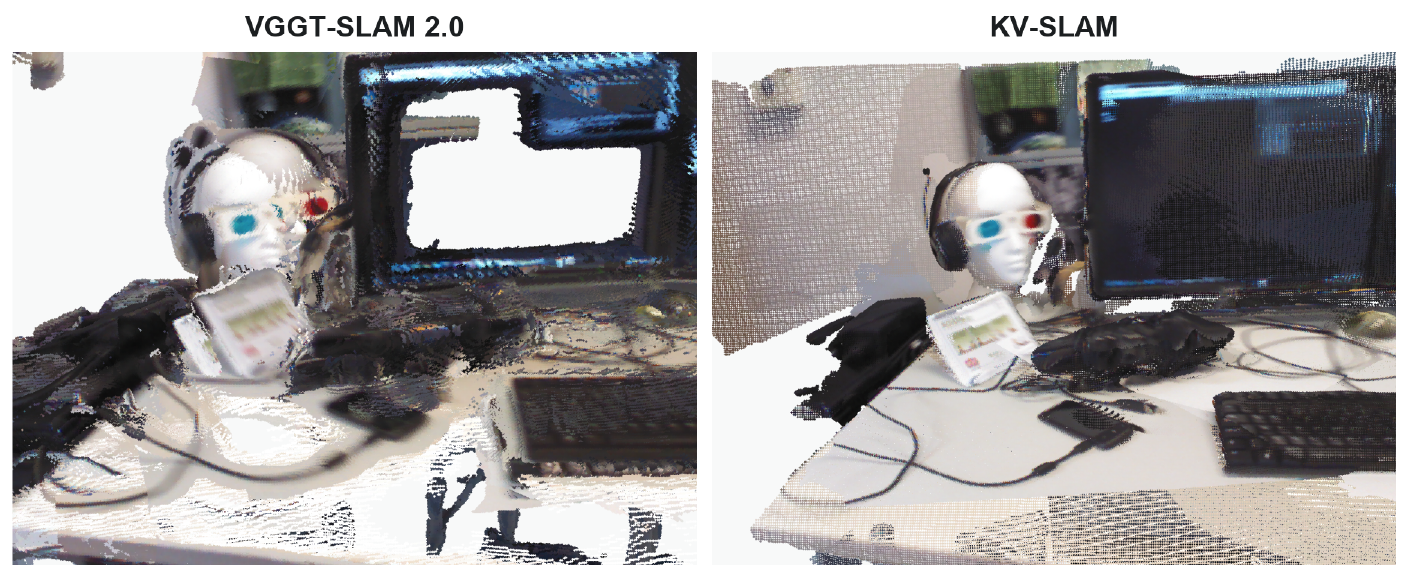}{7-Scenes, Heads \texttt{seq-01}, frame~565.}{fig:supp-seven-map-views}
\clearpage
\noindent Beside the mannequin in Fig.~\ref{fig:supp-seven-map-views}, our map recovers the dark monitor screen where VGGT-SLAM~2.0 leaves a gap. In Fig.~\ref{fig:supp-redkitchen-map-view}, our map fills in the red cabinet doors beneath the counter. On EuRoC, the upright panel has a single right edge in our map and several offset edges in VGGT-SLAM~2.0 (Fig.~\ref{fig:supp-euroc-map-views}). The lower rungs of the ladder are also easier to see in our map (Fig.~\ref{fig:supp-v202-map-view}).\par\smallskip
\kvqualview{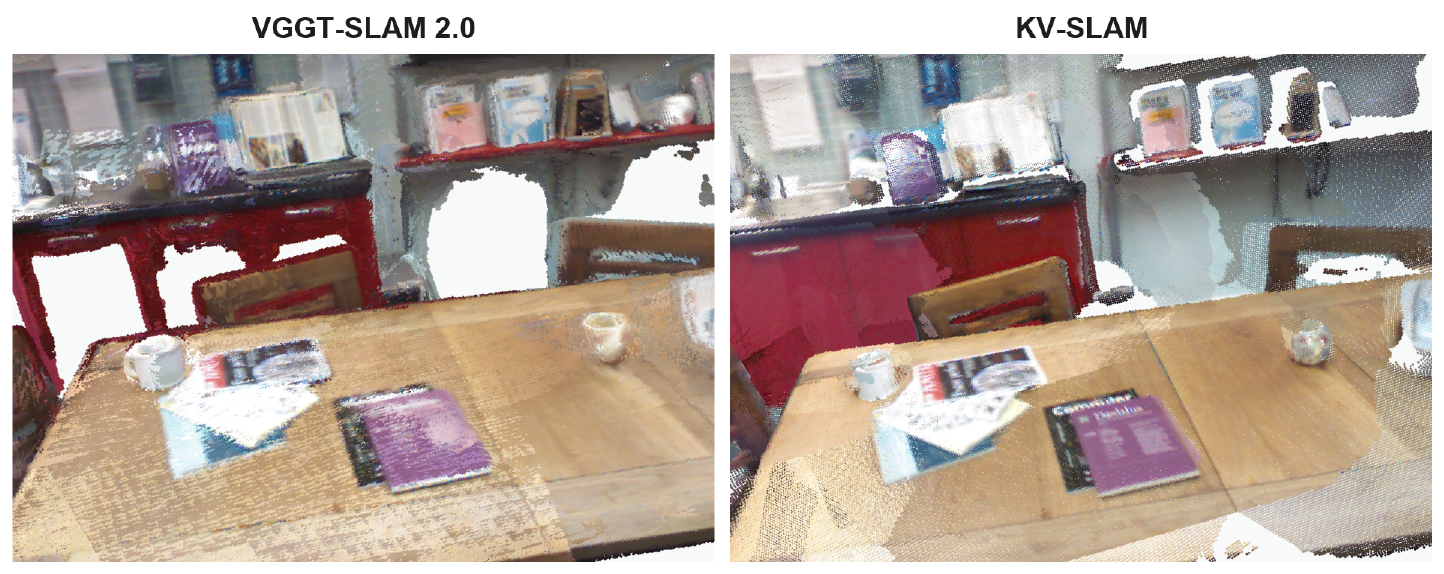}{7-Scenes, Red Kitchen \texttt{seq-01}, frame~965.}{fig:supp-redkitchen-map-view}
\medskip
\kvqualview{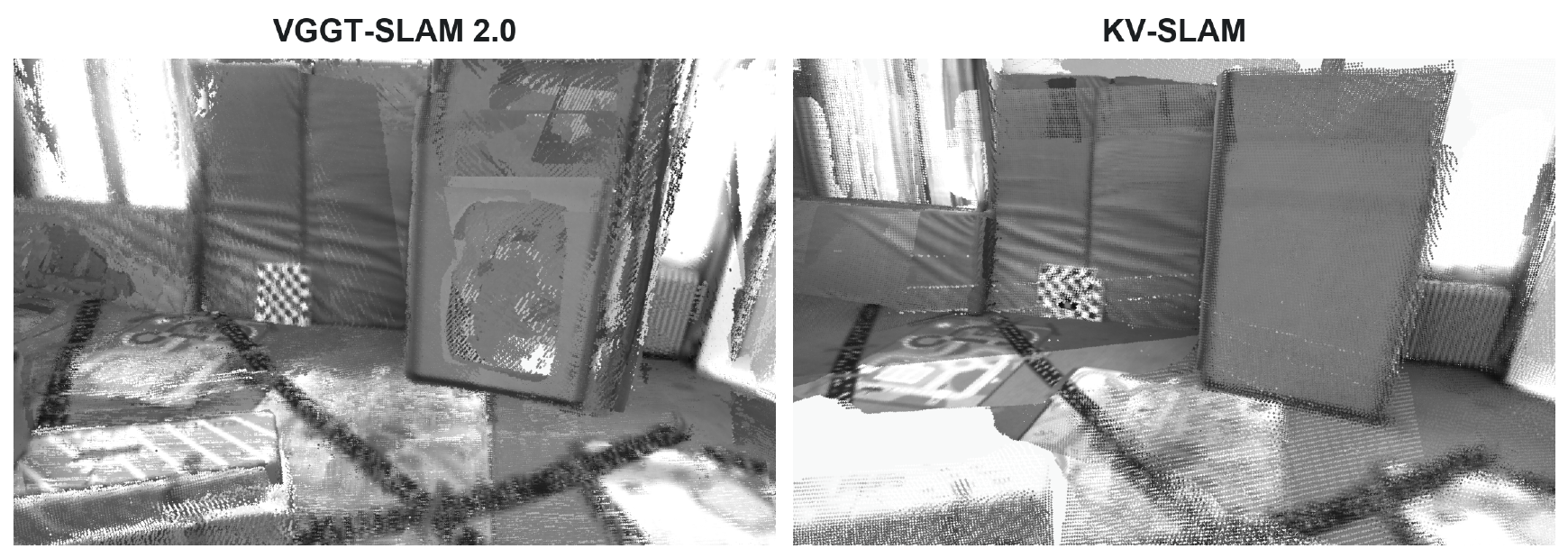}{EuRoC, \texttt{V1\_02\_medium}, frame~1325.}{fig:supp-euroc-map-views}
\medskip
\kvqualview{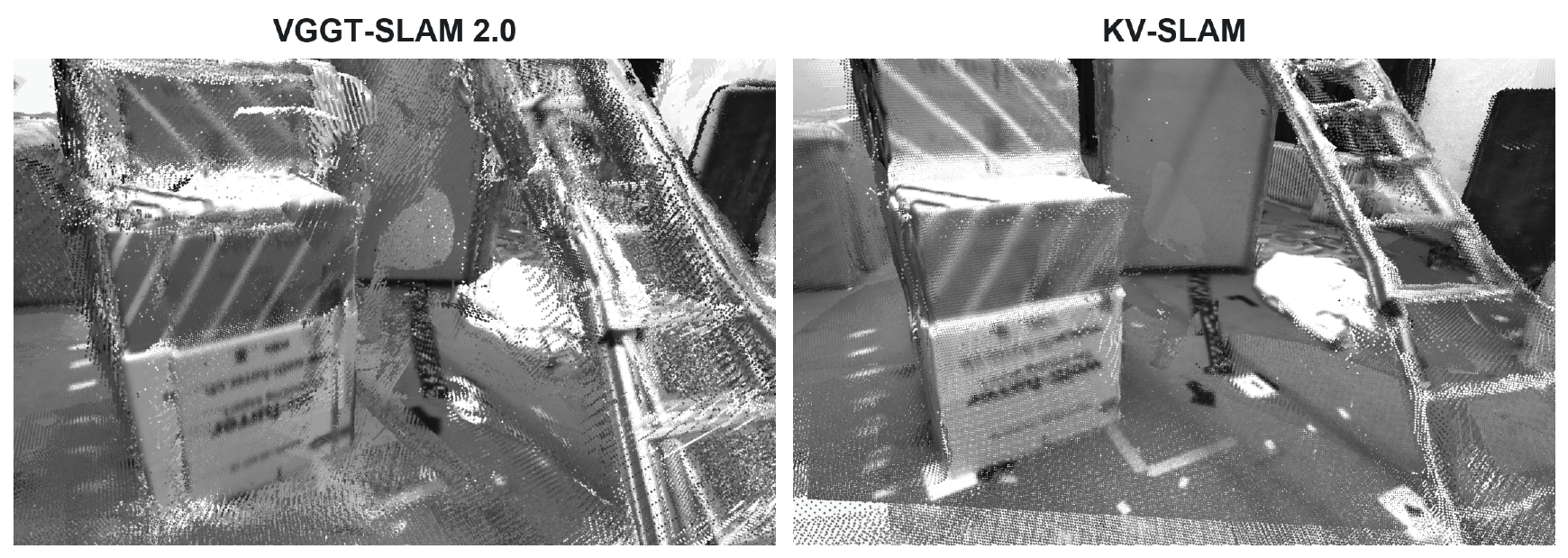}{EuRoC, \texttt{V2\_02\_medium}, frame~989.}{fig:supp-v202-map-view}
\clearpage
\newcommand{\kvoutdoorview}[3]{%
  \noindent\begin{minipage}{\textwidth}
    \centering
    \captionsetup{type=figure,skip=2pt}
    \includegraphics[width=\linewidth,height=0.448\textheight,keepaspectratio]{#1}
    \caption{#2}\label{#3}
  \end{minipage}\par
}
\noindent The outdoor overviews pair each method's map with its estimated trajectory. In Fig.~\ref{fig:supp-kitti00-loger-kv}, A and D show the same road barrier on visits separated by 2.36~km of driving. In our map, the two markers sit side by side on the same street. LoGeR places them on separate streets.\par\smallskip
\kvoutdoorview{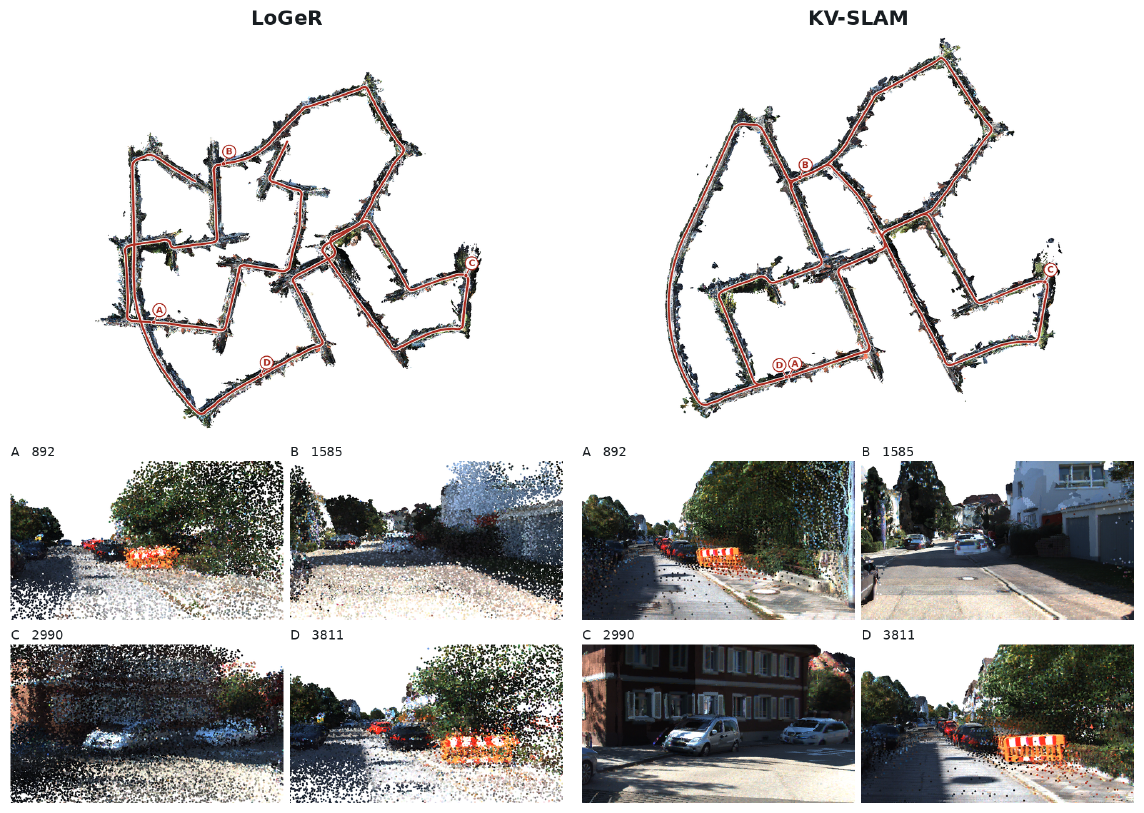}{KITTI, sequence 00.}{fig:supp-kitti00-loger-kv}
\medskip
\kvoutdoorview{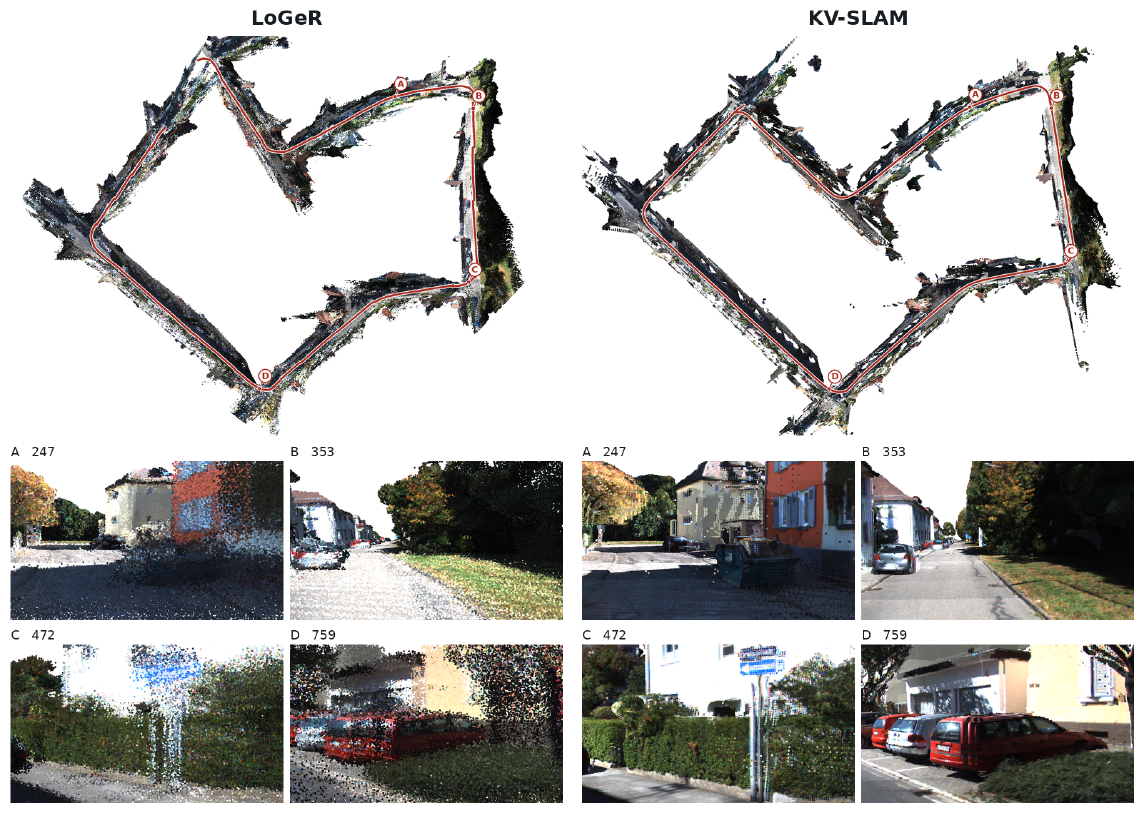}{KITTI, sequence 07.}{fig:supp-kitti-loger-kv}
\clearpage
\noindent At Christ Church (Fig.~\ref{fig:supp-oxford-christ05-loger-kv}), view B looks across the open quadrangle. In the covered passage in D, our map resolves the handrail beneath the arches.\par\smallskip
\kvoutdoorview{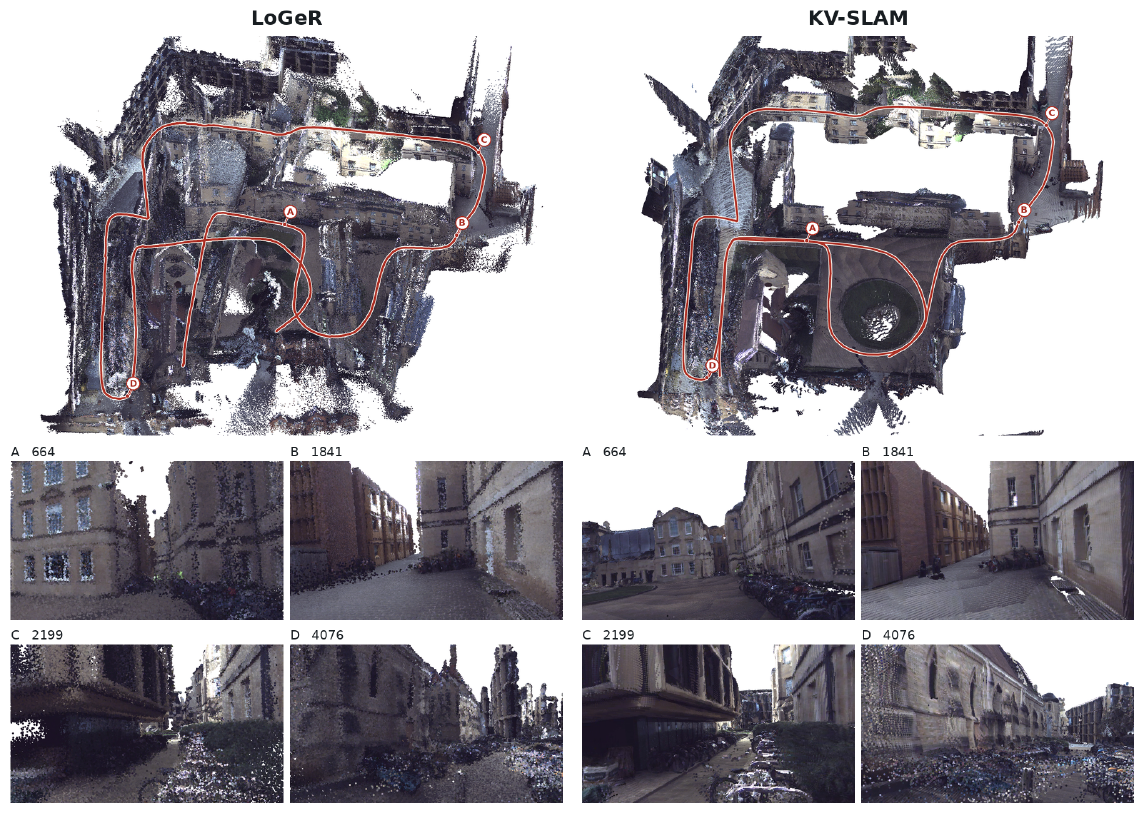}{Oxford Spires, Observatory Quarter 02.}{fig:supp-oxford-loger-kv}
\medskip
\kvoutdoorview{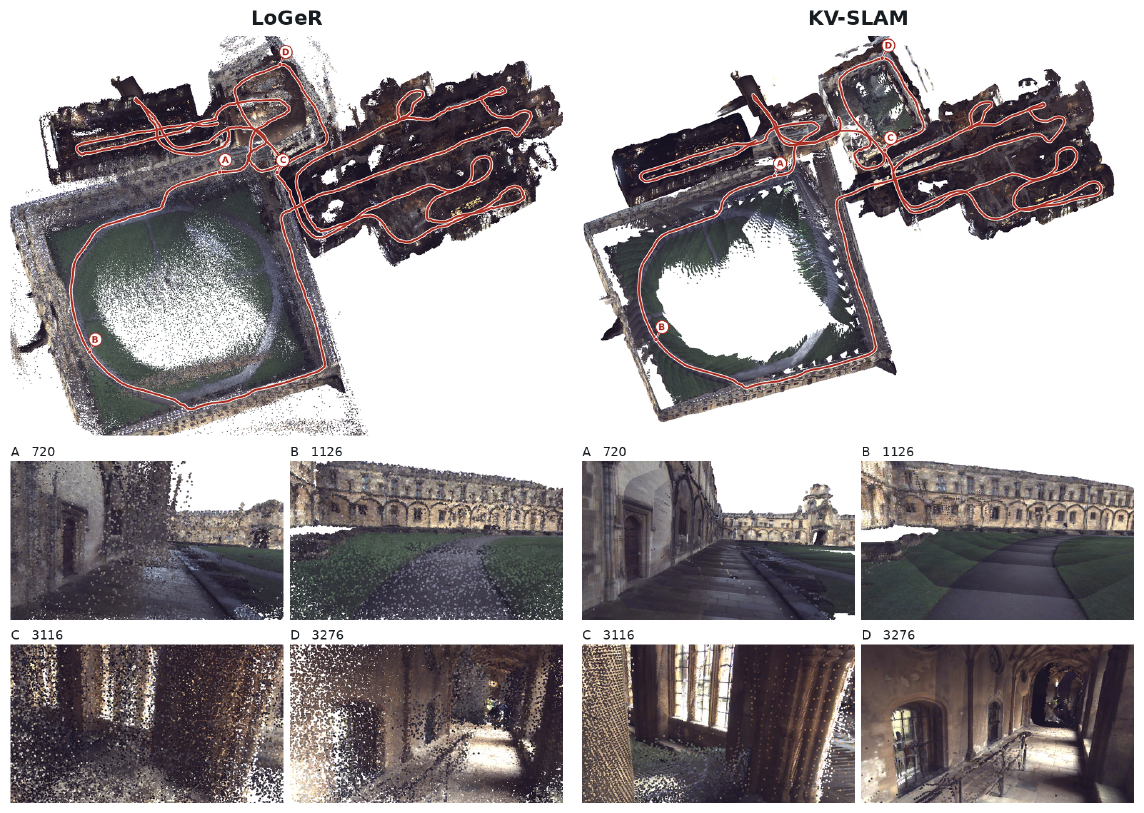}{Oxford Spires, Christ Church 05.}{fig:supp-oxford-christ05-loger-kv}
\endgroup
\twocolumn

\section{Initialisation}

With $A=\{I_0\}$, we build the initial KV cache from $(I_0,I_0)$ using bidirectional attention (Eq.~\eqref{eq:method-kv-construction}) and begin tracking against this cache. The first camera frame defines the world frame, so $S_0=\mathbf{I}$. When geometric support is insufficient (Eq.~\eqref{eq:method-insufficient-support}), we add the current frame to $A$ and rebuild the cache using each selected keyframe once.

If the sequence ends with fewer than six keyframes, we use the keyframe poses and pointmaps from the latest joint inference as the final result. Once $A$ contains six keyframes, including $I_0$, we commit them to the backend with a prior on $S_0$ and relative pose constraints between consecutive keyframes. The system then operates as described in Secs.~\ref{sec:method-tracking}--\ref{sec:method-mapping}.

\section{Evaluation Setup}

\subsection{Additional Details on Baselines}

We use GeoCalib~\cite{veicht2024geocalib} to estimate camera intrinsics from the first RGB frame of each sequence and pass these estimates to DROID-SLAM. Adapting VGGT-SLAM~2.0~\cite{maggio2025vggt-slam2} to $\pi^3$X would require selecting and validating a counterpart to VGGT attention layer~22 for loop verification. We therefore replace the backbone in the original VGGT-SLAM pipeline~\cite{maggio2025vggt} with $\pi^3$X to create $\pi^3$X-SLAM, a controlled baseline that separates the contribution of our system design from that of its backbone.

On Oxford Spires Christ Church~02, MASt3R-SLAM exhausted GPU memory while assembling bidirectional match confidences. On KITTI~09, the $\pi^3$X-SLAM backend encountered a singular matrix during $\mathrm{SL}(4)$ optimisation after adding a loop factor. For these two entries, the average ATE of the data set is computed on the completed sequences.

\subsection{Implementation Details}
We use the same KV-SLAM settings for the main comparisons on all indoor and outdoor benchmarks, without per-dataset or per-sequence retuning.

\noindent\textbf{Tracking and map reuse.} A reference pixel is confident if its confidence is finite and at least $\tau_{\mathrm{conf}}=0.10$. In Eq.~\eqref{eq:method-insufficient-support}, the thresholds for strong pairwise support, joint coverage and minimum pairwise support are $(\tau_{\mathrm{strong}},\tau_{\mathrm{cov}},\tau_{\mathrm{pair}})=(0.42,0.80,0.25)$, respectively. Map reuse requires both the coverage and minimum pairwise support thresholds before and after rebuilding the cache.

\noindent\textbf{Historical view selection.} The mapping budget is $k=16$ views, including the current frame. We consider at most $N_{\mathrm{pool}}=32$ historical candidates and use a spatial search radius of $r_{\mathrm{sp}}=5$ in world-coordinate units. A candidate qualifies if it covers at least $3\%$ of the valid pixels in the current view. Greedy selection targets a fraction $\tau_{\mathrm{sel}}=0.95$ of the qualified pool's support.

\noindent\textbf{Pointmap fusion.} After scale alignment, we fuse same-pixel observations if their depths differ by at most $20\%$ of the stored depth and their viewing rays differ by at most $5^\circ$.

\noindent\textbf{Loop closure and graph optimisation.} SALAD retrieves up to three candidates with descriptor $\ell_2$ distance below $\tau_{\mathrm{ret}}=1.0$. In each direction, the matched-reference and unique-target fractions must both reach $\tau_{\mathrm{loop}}=0.10$. We optimise every $N_{\mathrm{opt}}=32$ committed keyframes, after each accepted loop and at sequence end.

\subsection{Trajectory Evaluation}
To supplement the results in \cref{sec:camera-pose-estimation}, we report per-sequence absolute trajectory error (ATE) on all five benchmarks (Tables~\ref{tab:supp-ate-tum}--\ref{tab:supp-ate-outdoor}).

\begin{table}[!h]
\centering
\caption{Absolute trajectory error (ATE, m) on TUM RGB-D. }
\label{tab:supp-ate-tum}
\setlength{\tabcolsep}{1pt}
\fontsize{6.8}{8}\selectfont
\renewcommand{\arraystretch}{1.1}
\resizebox{\columnwidth}{!}{%
\begin{tabular}{@{}lcccccccccc@{}}
\toprule
\multicolumn{1}{c}{\multirow{2}{*}{Method}} & \multicolumn{9}{c}{TUM RGB-D} & \multirow{2}{*}{Avg.} \\
\cmidrule(lr){2-10}
 & 360 & desk & desk2 & floor & plant & room & rpy & teddy & xyz & \\
\midrule
DROID-SLAM~\cite{teed2021droid} & 0.196 & 0.032 & 0.090 & \secondscore{0.042} & 0.042 & 0.662 & 0.051 & 0.038 & \bestscore{0.012} & 0.130 \\
MASt3R-SLAM~\cite{murai2025mast3r} & 0.070 & 0.035 & 0.055 & 0.056 & 0.035 & 0.118 & 0.041 & 0.116 & 0.020 & 0.060 \\
$\pi^3$X-SLAM & 0.139 & 0.051 & 0.060 & 0.236 & \secondscore{0.028} & 0.083 & 0.031 & 0.178 & \secondscore{0.014} & 0.091 \\
VGGT-SLAM~2.0~\cite{maggio2025vggt-slam2} & \secondscore{0.061} & \secondscore{0.025} & \bestscore{0.026} & 0.043 & 0.029 & \secondscore{0.064} & 0.029 & \secondscore{0.037} & 0.020 & \secondscore{0.037} \\
VGGT-Long~\cite{deng2025vggtlong} & 0.063 & 0.061 & 0.060 & 0.111 & 0.062 & 0.171 & 0.037 & 0.125 & 0.053 & 0.083 \\
LingBot-Map~\cite{chen2026geometric} & 0.092 & 0.036 & 0.039 & 0.057 & 0.036 & 0.068 & \bestscore{0.022} & 0.041 & 0.015 & 0.045 \\
LoGeR~\cite{zhang2026loger} & 0.136 & 0.045 & 0.048 & 0.090 & 0.141 & 0.154 & 0.029 & 0.123 & 0.021 & 0.087 \\
\textbf{Ours} & \bestscore{0.047} & \bestscore{0.019} & \secondscore{0.033} & \bestscore{0.041} & \bestscore{0.021} & \bestscore{0.043} & \secondscore{0.024} & \bestscore{0.032} & \bestscore{0.012} & \bestscore{0.030} \\
\bottomrule
\end{tabular}%
}
\end{table}

\begin{table}[!h]
\centering
\caption{Absolute trajectory error (ATE, m) on 7-Scenes. }
\label{tab:supp-ate-7scenes}
\setlength{\tabcolsep}{1pt}
\fontsize{6.8}{8}\selectfont
\renewcommand{\arraystretch}{1.1}
\resizebox{\columnwidth}{!}{%
\begin{tabular}{@{}lcccccccc@{}}
\toprule
\multicolumn{1}{c}{\multirow{2}{*}{Method}} & \multicolumn{7}{c}{7-Scenes} & \multirow{2}{*}{Avg.} \\
\cmidrule(lr){2-8}
 & chess & fire & heads & office & pumpkin & redkit. & stairs & \\
\midrule
DROID-SLAM~\cite{teed2021droid} & 0.044 & \secondscore{0.032} & 0.077 & 0.118 & 0.145 & 0.077 & \bestscore{0.019} & 0.073 \\
MASt3R-SLAM~\cite{murai2025mast3r} & 0.063 & 0.046 & 0.029 & 0.103 & \secondscore{0.114} & 0.074 & \secondscore{0.032} & \secondscore{0.066} \\
$\pi^3$X-SLAM & 0.039 & 0.036 & 0.027 & \secondscore{0.099} & 0.142 & \secondscore{0.036} & 0.124 & 0.072 \\
VGGT-SLAM~2.0~\cite{maggio2025vggt-slam2} & \secondscore{0.038} & \bestscore{0.027} & 0.022 & 0.105 & 0.136 & 0.054 & 0.092 & 0.068 \\
VGGT-Long~\cite{deng2025vggtlong} & 0.051 & 0.061 & 0.055 & 0.104 & 0.224 & 0.071 & 0.056 & 0.089 \\
LingBot-Map~\cite{chen2026geometric} & \bestscore{0.035} & 0.037 & \bestscore{0.019} & 0.126 & 0.149 & 0.055 & 0.120 & 0.077 \\
LoGeR~\cite{zhang2026loger} & 0.051 & 0.049 & 0.038 & 0.108 & 0.155 & 0.087 & 0.043 & 0.076 \\
\textbf{Ours} & \secondscore{0.038} & 0.036 & \secondscore{0.021} & \bestscore{0.059} & \bestscore{0.093} & \bestscore{0.033} & 0.035 & \bestscore{0.045} \\
\bottomrule
\end{tabular}%
}
\end{table}

\raggedbottom
\noindent\begin{minipage}{\columnwidth}
\centering
\captionsetup{skip=3pt}
\captionof{table}{Absolute trajectory error (ATE, m) on EuRoC.}
\label{tab:supp-ate-euroc}
\setlength{\tabcolsep}{1pt}
\fontsize{6.8}{8}\selectfont
\renewcommand{\arraystretch}{1.0}
\resizebox{\linewidth}{!}{%
\begin{tabular}{@{}lcccccccccccc@{}}
\toprule
\multicolumn{1}{c}{\multirow{2}{*}{Method}} & \multicolumn{11}{c}{EuRoC} & \multirow{2}{*}{Avg.} \\
\cmidrule(lr){2-12}
 & V101 & V102 & V103 & V201 & V202 & V203 & MH01 & MH02 & MH03 & MH04 & MH05 & \\
\midrule
DROID-SLAM~\cite{teed2021droid} & 1.267 & 1.631 & 0.261 & 1.743 & 1.460 & 1.883 & 0.098 & \bestscore{0.080} & \secondscore{0.120} & \bestscore{0.140} & \bestscore{0.176} & 0.805 \\
MASt3R-SLAM~\cite{murai2025mast3r} & 0.101 & 0.121 & 0.121 & 0.151 & 0.099 & 0.171 & 0.157 & 0.126 & 0.200 & 0.274 & 0.313 & 0.167 \\
$\pi^3$X-SLAM & \bestscore{0.049} & 0.085 & 0.219 & 0.083 & 2.119 & 1.401 & 0.525 & 4.933 & 0.864 & 6.504 & 1.480 & 1.660 \\
VGGT-SLAM~2.0~\cite{maggio2025vggt-slam2} & \secondscore{0.053} & \secondscore{0.078} & \secondscore{0.077} & \secondscore{0.078} & \bestscore{0.060} & \secondscore{0.084} & \secondscore{0.095} & 0.165 & 0.213 & 0.411 & 0.358 & \secondscore{0.152} \\
VGGT-Long~\cite{deng2025vggtlong} & 0.159 & 0.277 & 0.383 & 0.172 & 0.158 & 0.279 & 0.588 & 0.879 & 0.474 & 0.763 & 0.707 & 0.440 \\
LingBot-Map~\cite{chen2026geometric} & 0.182 & 0.290 & 0.210 & 0.132 & 0.138 & 0.198 & 0.473 & 0.899 & 1.092 & 1.338 & 1.723 & 0.607 \\
LoGeR~\cite{zhang2026loger} & 0.448 & 0.735 & 1.411 & 0.387 & 0.996 & 1.470 & 0.475 & 0.830 & 1.339 & 2.239 & 1.915 & 1.113 \\
\textbf{Ours} & 0.068 & \bestscore{0.063} & \bestscore{0.066} & \bestscore{0.046} & \secondscore{0.061} & \bestscore{0.069} & \bestscore{0.087} & \secondscore{0.097} & \bestscore{0.077} & \secondscore{0.261} & \secondscore{0.181} & \bestscore{0.098} \\
\bottomrule
\end{tabular}%
}
\end{minipage}\par\smallskip

\noindent\begin{minipage}{\columnwidth}
\centering
\captionsetup{skip=3pt}
\captionof{table}{Absolute trajectory error (ATE, m) on KITTI~\cite{geiger2012kitti} and Oxford Spires~\cite{tao2025oxfordspires}. }
\label{tab:supp-ate-outdoor}
\setlength{\tabcolsep}{1pt}
\scriptsize
\begingroup
\resizebox{\columnwidth}{!}{%
\begin{tabular}{@{}lcccccccccccc@{}}
\toprule
\multicolumn{1}{c}{\multirow{2}{*}{Method}} & \multicolumn{11}{c}{KITTI} & \multirow{2}{*}{Avg.} \\
\cmidrule(lr){2-12}
 & 00 & 01 & 02 & 03 & 04 & 05 & 06 & 07 & 08 & 09 & 10 & \\
\midrule
\emph{Frames} & 4541 & 1101 & 4661 & 801 & 271 & 2761 & 1101 & 1101 & 4071 & 1591 & 1201 & 2109 \\
\emph{Length (m)} & 3724.19 & 2453.20 & 5067.23 & 560.89 & 393.65 & 2205.58 & 1232.88 & 694.70 & 3222.80 & 1705.05 & 919.52 & 2016.33 \\
\emph{m/frame} & 0.820 & 2.228 & 1.087 & 0.700 & 1.453 & 0.799 & 1.120 & 0.631 & 0.792 & 1.072 & 0.766 & 1.042 \\
\midrule
DROID-SLAM~\cite{teed2021droid} & 191.15 & 75.92 & 278.59 & 155.72 & \secondscore{1.15} & 159.67 & 137.46 & 85.73 & 260.46 & 91.39 & 32.81 & 133.64 \\
MASt3R-SLAM~\cite{murai2025mast3r} & 173.97 & 323.88 & 174.21 & 8.48 & 13.28 & 140.93 & \secondscore{3.92} & \bestscore{1.70} & 169.64 & 158.85 & 63.94 & 112.07 \\
$\pi^3$X-SLAM & 190.85 & 669.38 & 293.07 & 166.32 & 4.02 & 158.29 & 171.58 & 90.90 & 258.05 & failure & 214.34 & 221.68 \\
VGGT-SLAM~2.0~\cite{maggio2025vggt-slam2} & 108.54 & 151.85 & 140.25 & 12.67 & 2.88 & 10.14 & 31.81 & 17.27 & 76.83 & 26.17 & 24.21 & 54.78 \\
VGGT-Long~\cite{deng2025vggtlong} & \bestscore{8.67} & 58.15 & 53.00 & 8.70 & 4.21 & \secondscore{9.87} & 4.69 & 2.63 & 73.01 & 31.91 & 27.80 & 25.69 \\
LingBot-Map~\cite{chen2026geometric} & 38.68 & 85.16 & 104.46 & 7.77 & \bestscore{0.88} & 33.84 & 5.15 & 7.85 & 28.87 & 31.73 & 34.67 & 34.46 \\
LoGeR~\cite{zhang2026loger} & 62.36 & \bestscore{41.69} & \bestscore{39.20} & \secondscore{4.86} & 1.80 & 41.12 & 13.97 & 16.09 & \secondscore{26.53} & \secondscore{22.96} & \bestscore{8.81} & \secondscore{25.40} \\
\textbf{Ours} & \secondscore{9.04} & \secondscore{53.19} & \secondscore{40.50} & \bestscore{3.62} & 1.85 & \bestscore{8.85} & \bestscore{3.35} & \secondscore{2.31} & \bestscore{22.35} & \bestscore{14.86} & \secondscore{9.81} & \bestscore{15.43} \\
\bottomrule
\end{tabular}%
}
\endgroup
\par\vspace{6pt}
\resizebox{\columnwidth}{!}{%
\begin{tabular}{@{}lcccccccccccc@{}}
\toprule
\multicolumn{1}{c}{\multirow{2}{*}{Method}} & \multicolumn{11}{c}{Oxford Spires} & \multirow{2}{*}{Avg.} \\
\cmidrule(lr){2-12}
 & keb\_02 & keb\_03 & keb\_04 & keb\_05 & obs\_01 & obs\_02 & ble\_05 & chr\_02 & chr\_03 & chr\_05 & bod\_02 & \\
\midrule
\emph{Frames} & 5969 & 5682 & 13518 & 11544 & 5746 & 5469 & 6755 & 11775 & 6204 & 3961 & 4966 & 7417 \\
\emph{Length (m)} & 293.66 & 283.16 & 782.82 & 705.69 & 396.99 & 392.68 & 386.37 & 642.29 & 265.61 & 813.25 & 689.24 & 513.80 \\
\emph{m/frame} & 0.049 & 0.050 & 0.058 & 0.061 & 0.069 & 0.072 & 0.057 & 0.055 & 0.043 & 0.205 & 0.139 & 0.078 \\
\midrule
DROID-SLAM~\cite{teed2021droid} & 23.97 & 26.71 & \bestscore{0.54} & 41.14 & 27.51 & 23.37 & 41.08 & 31.40 & 16.27 & 21.02 & 77.59 & 30.05 \\
MASt3R-SLAM~\cite{murai2025mast3r} & \secondscore{2.89} & 29.28 & \thirdscore{2.38} & 28.73 & \thirdscore{2.14} & 22.48 & 39.11 & OOM & \thirdscore{0.78} & 41.02 & 30.19 & 19.90 \\
$\pi^3$X-SLAM & 26.02 & 2.99 & 20.20 & 38.57 & 2.82 & 5.23 & 14.51 & 36.94 & 18.18 & 36.42 & 84.30 & 26.02 \\
VGGT-SLAM~2.0~\cite{maggio2025vggt-slam2} & 18.01 & 14.93 & 17.14 & 13.40 & 2.23 & \thirdscore{2.20} & \bestscore{1.52} & \secondscore{3.69} & \secondscore{0.37} & \thirdscore{13.44} & 19.59 & 9.68 \\
VGGT-Long~\cite{deng2025vggtlong} & \bestscore{1.74} & 14.68 & 32.29 & \secondscore{4.60} & 3.69 & 5.67 & 10.77 & 11.71 & 4.01 & 15.03 & 16.28 & 10.95 \\
LingBot-Map~\cite{chen2026geometric} & 3.36 & \bestscore{2.43} & 3.71 & \thirdscore{9.76} & \secondscore{1.79} & \secondscore{1.58} & \secondscore{2.42} & 22.69 & 2.82 & 35.59 & \secondscore{8.73} & \thirdscore{8.62} \\
LoGeR~\cite{zhang2026loger} & 4.06 & \thirdscore{2.96} & 6.38 & 6.01 & 7.10 & 6.98 & 6.51 & \thirdscore{6.51} & 1.81 & \secondscore{10.32} & \thirdscore{13.76} & \secondscore{6.58} \\
\textbf{Ours} & \thirdscore{3.96} & \secondscore{2.55} & \secondscore{1.98} & \bestscore{1.40} & \bestscore{1.65} & \bestscore{1.05} & \thirdscore{2.60} & \bestscore{2.68} & \bestscore{0.24} & \bestscore{5.80} & \bestscore{5.48} & \bestscore{2.67} \\
\bottomrule
\end{tabular}%
}
\end{minipage}\par\smallskip

\subsection{Geometry Evaluation}
To supplement the results in \cref{sec:dense-reconstruction}, we report per-sequence dense reconstruction errors on 7-Scenes (seq-01) and EuRoC Vicon (Tables~\ref{tab:supp-reconstruction-7scenes} and~\ref{tab:supp-reconstruction-euroc}).

\noindent\begin{minipage}{\columnwidth}
\centering
\captionsetup{skip=3pt}
\captionof{table}{Per-sequence dense reconstruction errors on 7-Scenes (seq-01) (cm).}
\label{tab:supp-reconstruction-7scenes}
\setlength{\tabcolsep}{2pt}
\fontsize{7}{8.3}\selectfont
\resizebox{\columnwidth}{!}{%
\begin{tabular}{@{}lrrrrr@{\hspace{\dimexpr2\tabcolsep+0.6em\relax}}crr@{}}
\toprule
\multicolumn{1}{c}{\multirow{2}{*}{Method}} & \multicolumn{7}{c}{\textit{Accuracy}} & \multirow{2}{*}{Avg.} \\
\cmidrule(lr){2-8}
 & chess & fire & heads & office & \multicolumn{1}{c}{pumpkin} & redkit. & stairs & \\
\midrule
DROID-SLAM~\cite{teed2021droid} & 3.10 & 2.11 & 3.10 & \underline{3.67} & 9.17 & 3.22 & \textbf{2.69} & \underline{3.87} \\
MASt3R-SLAM~\cite{murai2025mast3r} & 7.87 & 2.59 & 2.13 & 3.72 & \underline{7.57} & 6.14 & \underline{3.45} & 4.78 \\
$\pi^3$X-SLAM & \textbf{1.65} & \textbf{1.18} & \textbf{1.22} & 4.45 & 16.67 & \textbf{1.80} & 12.76 & 5.68 \\
VGGT-SLAM~2.0~\cite{maggio2025vggt-slam2} & 2.32 & 1.53 & \underline{1.28} & 4.04 & \textbf{7.54} & 2.86 & 5.77 & \textbf{3.62} \\
VGGT-Long~\cite{deng2025vggtlong} & \underline{1.73} & \underline{1.46} & 3.21 & 5.28 & 12.25 & 3.54 & 4.82 & 4.61 \\
LingBot-Map~\cite{chen2026geometric} & 7.60 & 2.89 & 3.16 & 4.68 & 11.27 & 4.49 & 7.41 & 5.93 \\
LoGeR~\cite{zhang2026loger} & 6.65 & 3.18 & 2.85 & 4.10 & 13.66 & 3.07 & 5.78 & 5.61 \\
\textbf{Ours} & 5.45 & 1.53 & 1.94 & \textbf{3.43} & 10.47 & \underline{2.61} & 6.06 & 4.50 \\
\midrule
\multicolumn{1}{c}{\multirow{2}{*}{Method}} & \multicolumn{7}{c}{\textit{Completion}} & \multirow{2}{*}{Avg.} \\
\cmidrule(lr){2-8}
 & chess & fire & heads & office & \multicolumn{1}{c}{pumpkin} & redkit. & stairs & \\
\midrule
DROID-SLAM~\cite{teed2021droid} & 15.37 & 6.10 & 8.87 & 9.31 & 24.27 & 9.95 & 17.24 & 13.02 \\
MASt3R-SLAM~\cite{murai2025mast3r} & 6.40 & 1.65 & 2.50 & 5.14 & \underline{4.68} & 4.25 & 14.92 & 5.65 \\
$\pi^3$X-SLAM & 5.97 & 2.69 & 3.82 & 7.87 & 18.48 & 3.97 & 12.44 & 7.89 \\
VGGT-SLAM~2.0~\cite{maggio2025vggt-slam2} & 4.98 & 5.80 & 4.17 & 9.64 & 12.20 & 5.90 & 18.19 & 8.70 \\
VGGT-Long~\cite{deng2025vggtlong} & 7.09 & 4.86 & 4.18 & 8.15 & 5.47 & 7.28 & 16.54 & 7.65 \\
LingBot-Map~\cite{chen2026geometric} & \underline{3.64} & \underline{0.86} & \underline{1.02} & \underline{4.12} & 4.98 & \underline{2.30} & 11.46 & 4.05 \\
LoGeR~\cite{zhang2026loger} & \textbf{2.23} & \textbf{0.47} & \textbf{0.63} & \textbf{2.22} & 7.67 & \textbf{1.17} & \underline{8.60} & \textbf{3.28} \\
\textbf{Ours} & 3.88 & 2.52 & 2.25 & 4.24 & \textbf{3.87} & 4.69 & \textbf{4.95} & \underline{3.77} \\
\midrule
\multicolumn{1}{c}{\multirow{2}{*}{Method}} & \multicolumn{7}{c}{\textit{Chamfer}} & \multirow{2}{*}{Avg.} \\
\cmidrule(lr){2-8}
 & chess & fire & heads & office & \multicolumn{1}{c}{pumpkin} & redkit. & stairs & \\
\midrule
DROID-SLAM~\cite{teed2021droid} & 9.24 & 4.11 & 5.99 & 6.49 & 16.72 & 6.58 & 9.97 & 8.44 \\
MASt3R-SLAM~\cite{murai2025mast3r} & 7.13 & 2.12 & 2.32 & 4.43 & \textbf{6.12} & 5.20 & 9.19 & 5.22 \\
$\pi^3$X-SLAM & \underline{3.81} & 1.93 & 2.52 & 6.16 & 17.58 & \underline{2.88} & 12.60 & 6.78 \\
VGGT-SLAM~2.0~\cite{maggio2025vggt-slam2} & \textbf{3.65} & 3.66 & 2.73 & 6.84 & 9.87 & 4.38 & 11.98 & 6.16 \\
VGGT-Long~\cite{deng2025vggtlong} & 4.41 & 3.16 & 3.69 & 6.72 & 8.86 & 5.41 & 10.68 & 6.13 \\
LingBot-Map~\cite{chen2026geometric} & 5.62 & \underline{1.87} & \underline{2.09} & 4.40 & 8.12 & 3.39 & 9.44 & 4.99 \\
LoGeR~\cite{zhang2026loger} & 4.44 & \textbf{1.82} & \textbf{1.74} & \textbf{3.16} & 10.66 & \textbf{2.12} & \underline{7.19} & \underline{4.45} \\
\textbf{Ours} & 4.66 & 2.02 & 2.10 & \underline{3.84} & \underline{7.17} & 3.65 & \textbf{5.50} & \textbf{4.13} \\
\bottomrule
\end{tabular}%
}
\end{minipage}\par\smallskip

\noindent\begin{minipage}{\columnwidth}
\centering
\captionof{table}{Per-sequence dense reconstruction errors on EuRoC Vicon (cm).}
\label{tab:supp-reconstruction-euroc}
\setlength{\tabcolsep}{2pt}
\fontsize{7}{8.3}\selectfont
\resizebox{\columnwidth}{!}{%
\begin{tabular}{@{}lrrrrrrr@{}}
\toprule
\multicolumn{1}{c}{\multirow{2}{*}{Method}} & \multicolumn{6}{c}{\textit{Accuracy}} & \multirow{2}{*}{Avg.} \\
\cmidrule(lr){2-7}
 & V101 & V102 & V103 & V201 & V202 & V203 & \\
\midrule
DROID-SLAM~\cite{teed2021droid} & 47.50 & 48.32 & \textbf{6.18} & 42.42 & 47.87 & 48.58 & 40.15 \\
MASt3R-SLAM~\cite{murai2025mast3r} & 7.03 & \textbf{6.16} & 8.94 & 8.90 & 9.87 & 10.35 & 8.54 \\
$\pi^3$X-SLAM & \textbf{5.01} & 10.48 & 30.09 & 10.64 & 49.98 & 47.03 & 25.54 \\
VGGT-SLAM~2.0~\cite{maggio2025vggt-slam2} & \underline{5.39} & 7.56 & \underline{6.79} & \underline{7.82} & \underline{7.15} & \textbf{8.11} & \underline{7.14} \\
VGGT-Long~\cite{deng2025vggtlong} & 11.83 & 25.11 & 35.46 & 10.63 & 12.56 & 15.28 & 18.48 \\
LingBot-Map~\cite{chen2026geometric} & 24.17 & 24.02 & 23.49 & 22.00 & 23.78 & 23.47 & 23.49 \\
LoGeR~\cite{zhang2026loger} & 23.39 & 31.20 & 41.67 & 20.35 & 32.75 & 42.79 & 32.02 \\
\textbf{Ours} & 6.95 & \underline{6.63} & 7.81 & \textbf{5.89} & \textbf{5.54} & \underline{9.65} & \textbf{7.08} \\
\midrule
\multicolumn{1}{c}{\multirow{2}{*}{Method}} & \multicolumn{6}{c}{\textit{Completion}} & \multirow{2}{*}{Avg.} \\
\cmidrule(lr){2-7}
 & V101 & V102 & V103 & V201 & V202 & V203 & \\
\midrule
DROID-SLAM~\cite{teed2021droid} & 45.96 & 49.76 & 23.44 & 48.65 & 46.81 & 49.87 & 44.08 \\
MASt3R-SLAM~\cite{murai2025mast3r} & 9.25 & \underline{4.44} & \textbf{7.13} & 10.93 & \underline{8.14} & 7.68 & 7.93 \\
$\pi^3$X-SLAM & 12.56 & 10.74 & 20.54 & 15.05 & 44.61 & 40.64 & 24.02 \\
VGGT-SLAM~2.0~\cite{maggio2025vggt-slam2} & 13.64 & 12.25 & 14.14 & 16.46 & 15.89 & 12.09 & 14.08 \\
VGGT-Long~\cite{deng2025vggtlong} & 22.57 & 16.63 & 27.12 & 19.76 & 20.37 & 9.64 & 19.35 \\
LingBot-Map~\cite{chen2026geometric} & \underline{7.16} & \textbf{4.29} & 8.01 & \underline{10.31} & 11.01 & \textbf{5.67} & \underline{7.74} \\
LoGeR~\cite{zhang2026loger} & 16.98 & 19.26 & 47.08 & 12.80 & 24.45 & 46.58 & 27.86 \\
\textbf{Ours} & \textbf{6.08} & 5.46 & \underline{7.50} & \textbf{8.72} & \textbf{7.22} & \underline{6.57} & \textbf{6.92} \\
\midrule
\multicolumn{1}{c}{\multirow{2}{*}{Method}} & \multicolumn{6}{c}{\textit{Chamfer}} & \multirow{2}{*}{Avg.} \\
\cmidrule(lr){2-7}
 & V101 & V102 & V103 & V201 & V202 & V203 & \\
\midrule
DROID-SLAM~\cite{teed2021droid} & 46.73 & 49.04 & 14.81 & 45.53 & 47.34 & 49.23 & 42.11 \\
MASt3R-SLAM~\cite{murai2025mast3r} & \underline{8.14} & \textbf{5.30} & \underline{8.04} & \underline{9.91} & \underline{9.00} & \underline{9.01} & \underline{8.23} \\
$\pi^3$X-SLAM & 8.79 & 10.61 & 25.32 & 12.84 & 47.29 & 43.83 & 24.78 \\
VGGT-SLAM~2.0~\cite{maggio2025vggt-slam2} & 9.51 & 9.90 & 10.47 & 12.14 & 11.52 & 10.10 & 10.61 \\
VGGT-Long~\cite{deng2025vggtlong} & 17.20 & 20.87 & 31.29 & 15.19 & 16.47 & 12.46 & 18.91 \\
LingBot-Map~\cite{chen2026geometric} & 15.66 & 14.16 & 15.75 & 16.15 & 17.39 & 14.57 & 15.61 \\
LoGeR~\cite{zhang2026loger} & 20.19 & 25.23 & 44.38 & 16.57 & 28.60 & 44.68 & 29.94 \\
\textbf{Ours} & \textbf{6.52} & \underline{6.04} & \textbf{7.65} & \textbf{7.31} & \textbf{6.38} & \textbf{8.11} & \textbf{7.00} \\
\bottomrule
\end{tabular}%
}
\end{minipage}\par\smallskip

\section{Additional Experiments and Analysis}

\subsection{Input Resolution}

We vary the input pixel budget while keeping all other settings at their default values. Preprocessing preserves the aspect ratio and rounds dimensions to multiples of 14. Tab.~\ref{tab:supp-pixel-budget} shows an accuracy--throughput trade-off across the three indoor datasets. The $224^2$ budget gives higher FPS but higher average ATE than $308^2$ on all three datasets. The $512^2$ budget gives lower average ATE before rounding, particularly on EuRoC, but substantially lower FPS.

\begin{table}[!h]
\centering
\caption{Effect of the input pixel budget. Absolute trajectory error (ATE, m) and average end-to-end FPS.}
\label{tab:supp-pixel-budget}
\setlength{\tabcolsep}{3pt}
\fontsize{7}{8.5}\selectfont
\begin{tabular*}{\columnwidth}{@{}l@{\extracolsep{\fill}}cccccc@{}}
\toprule
& \multicolumn{2}{c}{TUM} & \multicolumn{2}{c}{7-Scenes} & \multicolumn{2}{c}{EuRoC} \\
\cmidrule(lr){2-3}\cmidrule(lr){4-5}\cmidrule(lr){6-7}
Budget & ATE $\downarrow$ & FPS $\uparrow$ & ATE $\downarrow$ & FPS $\uparrow$ & ATE $\downarrow$ & FPS $\uparrow$ \\
\midrule
$224^2$ & 0.042 & \textbf{33.48} & 0.055 & \textbf{37.76} & 0.120 & \textbf{31.84} \\
$308^2$ (default) & \textbf{0.030} & 29.49 & 0.045 & 34.95 & 0.098 & 26.55 \\
$512^2$ & \textbf{0.030} & 11.97 & \textbf{0.044} & 14.20 & \textbf{0.077} & 10.55 \\
\bottomrule
\end{tabular*}
\end{table}

\clearpage
\subsection{Pose Graph Optimisation Schedule}
We compare periodic optimisation every 1, 16, 32, or 64 physical keyframes, with additional solves on accepted loops and at the end of the sequence when needed. We also test optimisation only on accepted loops and at the end, and a final-only schedule that retains accepted loop factors but delays the solve until the end. We keep all other settings at their default values. Compared with final-only optimisation, KF1 reduces average ATE from 0.117 to 0.085~m on EuRoC and from 0.045 to 0.044~m on 7-Scenes (Tab.~\ref{tab:supp-optimisation-schedule}). Both schedules give 0.032~m on TUM at the reported precision. On EuRoC, throughput falls from 26.55~FPS with the default KF32 schedule to 20.56~FPS with KF1.\par
\smallskip
\noindent\begin{minipage}{\columnwidth}
\centering
\captionsetup{type=table,skip=5pt}
\caption{Effect of the pose graph optimisation schedule. Absolute trajectory error (ATE, m) and average end-to-end FPS. KF$n$ denotes optimisation every $n$ keyframes, on accepted loops, and at the end.}
\label{tab:supp-optimisation-schedule}
\setlength{\tabcolsep}{3pt}
\fontsize{7}{8.5}\selectfont
\begin{tabular*}{\columnwidth}{@{}l@{\extracolsep{\fill}}cccccc@{}}
\toprule
& \multicolumn{2}{c}{TUM} & \multicolumn{2}{c}{7-Scenes} & \multicolumn{2}{c}{EuRoC} \\
\cmidrule(lr){2-3}\cmidrule(lr){4-5}\cmidrule(lr){6-7}
Schedule & ATE $\downarrow$ & FPS $\uparrow$ & ATE $\downarrow$ & FPS $\uparrow$ & ATE $\downarrow$ & FPS $\uparrow$ \\
\midrule
KF1 & 0.032 & 26.23 & \textbf{0.044} & 31.52 & \textbf{0.085} & 20.56 \\
KF16 & 0.031 & 28.44 & 0.045 & 32.84 & 0.100 & 25.35 \\
KF32 (default) & \textbf{0.030} & \textbf{29.49} & 0.045 & \textbf{34.95} & 0.098 & \textbf{26.55} \\
KF64 & 0.032 & 28.51 & 0.045 & 33.11 & 0.098 & 25.36 \\
Loop and final & 0.032 & 28.59 & 0.045 & 33.12 & 0.096 & 25.37 \\
Final only & 0.032 & 28.32 & 0.045 & 32.93 & 0.117 & 25.04 \\
\bottomrule
\end{tabular*}
\end{minipage}\par

\addvspace{1.5\baselineskip}

\subsection{Depth Anything V3 as an Alternative Model}
In principle, KV-SLAM can be adapted to off-the-shelf geometric foundation models that provide the required camera poses and dense geometry. The adaptation is model-dependent. We evaluate KV-SLAM with DA3-Small and DA3-Giant~\cite{lin2025da3} to complement the results for the default $\pi^3$X backbone and demonstrate the framework's adaptability across models.

As shown in Tables~\ref{tab:supp-da3-tum}--\ref{tab:supp-da3-euroc}, KV-SLAM scales well with the capacity of its DA3 backbone. Switching from DA3-Small to DA3-Giant improves trajectory accuracy on all three datasets. DA3-Giant also achieves lower average ATE than the default $\pi^3$X backbone on TUM RGB-D, while $\pi^3$X is more accurate on 7-Scenes and EuRoC. With DA3-Small, KV-SLAM runs in real time on all three datasets and achieves the highest end-to-end frame rates among the tested backbones (Tab.~\ref{tab:supp-backbone-fps}). This trade-off suggests pairing a small model for per-frame tracking in the frontend with a larger model for keyframe reconstruction in the backend. This division of work could further improve KV-SLAM's real-time performance while maintaining trajectory accuracy.\par
\smallskip
\noindent\begin{minipage}{\columnwidth}
\centering
\captionsetup{type=table,skip=5pt}
\caption{Absolute trajectory error (ATE, m) with different backbones on TUM RGB-D.}
\label{tab:supp-da3-tum}
\setlength{\tabcolsep}{1pt}
\fontsize{6.8}{8}\selectfont
\renewcommand{\arraystretch}{1.25}
\resizebox{\columnwidth}{!}{%
\begin{tabular}{@{}lcccccccccc@{}}
\toprule
\multicolumn{1}{c}{\multirow{2}{*}{Backbone}} & \multicolumn{9}{c}{TUM RGB-D} & \multirow{2}{*}{Avg.} \\
\cmidrule(lr){2-10}
 & 360 & desk & desk2 & floor & plant & room & rpy & teddy & xyz & \\
\midrule
DA3-Small & 0.114 & 0.074 & 0.070 & 0.107 & 0.070 & 0.122 & 0.051 & 0.091 & 0.020 & 0.080 \\
DA3-Giant & \textbf{0.036} & \textbf{0.013} & \textbf{0.025} & \textbf{0.022} & \textbf{0.014} & \textbf{0.030} & \textbf{0.022} & \textbf{0.029} & \textbf{0.008} & \textbf{0.022} \\
$\pi^3$X (default) & 0.047 & 0.019 & 0.033 & 0.041 & 0.021 & 0.043 & 0.024 & 0.032 & 0.012 & 0.030 \\
\bottomrule
\end{tabular}%
}
\end{minipage}\par
\smallskip
\noindent\begin{minipage}{\columnwidth}
\centering
\captionsetup{type=table,skip=5pt}
\caption{Absolute trajectory error (ATE, m) with different backbones on 7-Scenes seq-01.}
\label{tab:supp-da3-7scenes}
\setlength{\tabcolsep}{1pt}
\fontsize{6.8}{8}\selectfont
\renewcommand{\arraystretch}{1.25}
\resizebox{\columnwidth}{!}{%
\begin{tabular}{@{}lcccccccc@{}}
\toprule
\multicolumn{1}{c}{\multirow{2}{*}{Backbone}} & \multicolumn{7}{c}{7-Scenes} & \multirow{2}{*}{Avg.} \\
\cmidrule(lr){2-8}
 & chess & fire & heads & office & pumpkin & redkit. & stairs & \\
\midrule
DA3-Small & 0.070 & 0.045 & 0.035 & 0.104 & 0.147 & 0.056 & 0.313 & 0.110 \\
DA3-Giant & \textbf{0.035} & \textbf{0.022} & \textbf{0.014} & 0.122 & 0.095 & 0.052 & 0.051 & 0.056 \\
$\pi^3$X (default) & 0.038 & 0.036 & 0.021 & \textbf{0.059} & \textbf{0.093} & \textbf{0.033} & \textbf{0.035} & \textbf{0.045} \\
\bottomrule
\end{tabular}%
}
\end{minipage}\par
\smallskip
\noindent\begin{minipage}{\columnwidth}
\centering
\captionsetup{type=table,skip=5pt}
\caption{Absolute trajectory error (ATE, m) with different backbones on EuRoC.}
\label{tab:supp-da3-euroc}
\setlength{\tabcolsep}{1pt}
\fontsize{6.8}{8}\selectfont
\renewcommand{\arraystretch}{1.25}
\resizebox{\linewidth}{!}{%
\begin{tabular}{@{}lcccccccccccc@{}}
\toprule
\multicolumn{1}{c}{\multirow{2}{*}{Backbone}} & \multicolumn{11}{c}{EuRoC} & \multirow{2}{*}{Avg.} \\
\cmidrule(lr){2-12}
 & V101 & V102 & V103 & V201 & V202 & V203 & MH01 & MH02 & MH03 & MH04 & MH05 & \\
\midrule
DA3-Small & 0.124 & 0.127 & 0.175 & 0.202 & 0.121 & 0.236 & 0.373 & 0.432 & 0.313 & 0.727 & 0.568 & 0.309 \\
DA3-Giant & \textbf{0.036} & \textbf{0.040} & \textbf{0.053} & \textbf{0.042} & \textbf{0.044} & \textbf{0.056} & 0.104 & 0.138 & 0.116 & 0.269 & 0.220 & 0.102 \\
$\pi^3$X (default) & 0.068 & 0.063 & 0.066 & 0.046 & 0.061 & 0.069 & \textbf{0.087} & \textbf{0.097} & \textbf{0.077} & \textbf{0.261} & \textbf{0.181} & \textbf{0.098} \\
\bottomrule
\end{tabular}%
}
\end{minipage}\par
\smallskip
\noindent\begin{minipage}{\columnwidth}
\centering
\captionsetup{type=table,skip=5pt}
\caption{Average end-to-end FPS for each backbone.}
\label{tab:supp-backbone-fps}
\setlength{\tabcolsep}{4pt}
\fontsize{7}{8.5}\selectfont
\begin{tabular*}{\columnwidth}{@{}l@{\extracolsep{\fill}}ccc@{}}
\toprule
Backbone & TUM & 7-Scenes & EuRoC \\
\midrule
DA3-Small & \textbf{53.18} & \textbf{85.80} & \textbf{51.00} \\
DA3-Giant & 28.12 & 36.60 & 29.22 \\
$\pi^3$X (default) & 29.49 & 34.95 & 26.55 \\
\bottomrule
\end{tabular*}
\end{minipage}\par

\clearpage

{
    \small
    \renewcommand{\refname}{Supplementary References}
    \bibliographystyle{ieeenat_fullname}
    \bibliography{main,prior-art}
}

\end{document}